\documentclass[journal]{new-aiaa}
\usepackage[utf8]{inputenc}
\usepackage{textcomp}
\usepackage{graphicx}
\usepackage{subcaption}
\usepackage{amsmath}
\usepackage{multicol}
\usepackage[version=4]{mhchem}
\usepackage{siunitx}
\usepackage{longtable,tabularx}
\usepackage{tikz}
\usetikzlibrary{shapes.geometric, arrows}
\usepackage{bm}
\usepackage{mathtools}
\usepackage{lineno}
\usepackage[dvipsnames]{xcolor}
\newcommand{\eqdef}{\stackrel{\triangle}{=}}

\tikzstyle{block} = [rectangle, rounded corners, minimum width=1cm, text width=3cm, minimum height=0.5cm, text centered, draw=black, fill=gray!30]
\tikzstyle{arrow1} = [thick, ->, >=stealth]
\tikzstyle{arrow2} = [thick, <-, >=stealth]
\title{Physics-Based Modeling and Simulation Framework for Variable-Topology Planetary Aerobot Analyses}

\author{Pierluigi Vergari\footnote{Corresponding Author, PhD Candidate, Department of Mechanical and Aerospace Engineering. Email: pierluigi.vergari@polito.it},
Matteo De Matteis\footnote{Mr. De Matteis performed this work while affiliated with Politecnico di Torino. Email: m.dematteis@lazzero.com},
Riccardo Apa\footnote{Dr. Apa performed this work while affiliated with Politecnico di Torino. Email: riccardo.apa@polito.it},
and Stefano Aliberti\footnote{PhD Candidate, Department of Mechanical and Aerospace Engineering. Email: stefano.aliberti@polito.it}}
\affil{Politecnico di Torino, Corso Duca degli Abruzzi 24, 10129 Turin, Italy}

\author{Marco B. Quadrelli\footnote{Senior Research Technologist in the Robotic Mobility \& Manipulation Section (358). Email: marco.b.quadrelli@jpl.nasa.gov},  
James Cutts\footnote{Dr. Cutts performed this work while affiliated with the Jet Propulsion Laboratory. Email: jim@cuttsfamily.org},  
Jacob Izraelevitz\footnote{Research Technologist in the Robotic Mobility \& Manipulation Section (358). Email: jacob.izraelevitz@jpl.nasa.gov},  
Ashish Goel\footnote{Research Technologist in the Robotic Mobility \& Manipulation Section (358). Email: ashish.goel@jpl.nasa.gov},  
Leonard Dorsky\footnote{Dr. Dorsky performed this work while affiliated with the Jet Propulsion Laboratory. Email: len.dorsky@yahoo.com},  
Eloise Marteau\footnote{Dr. Marteau, now with Apple Inc., performed this work while affiliated with the Jet Propulsion Laboratory. Email: elmarteau@gmail.com},  
Richard~Blomquist\footnote{Dr. Blomquist performed this work while affiliated with the Jet Propulsion Laboratory. Email: rblomquist6@gmail.com},
and Federico Rossi\footnote{Research Technologist in the Robotic Mobility \& Manipulation Section (358). Email: federico.rossi@jpl.nasa.gov}}
\affil{Jet Propulsion Laboratory, California Institute of Technology, 4800 Oak Grove Drive, Pasadena, CA 91011, USA}

\author{Marcello Romano\footnote{Full Professor, Chair of Astrodynamics. Email: marcello.romano@tum.de}}
\affil{Technical University of Munich (TUM), Willy-Messerschmitt-Str. 11, 82024 Taufkirchen, Germany}

\newif\ifrevmark
\revmarkfalse
\newcommand{\rev}[1]{\ifrevmark\textcolor{blue}{#1}\else#1\fi}
\ifrevmark\linenumbers\fi

\newcommand*\patchAmsMathEnvironmentForLineno[1]{%
  \expandafter\let\csname old#1\expandafter\endcsname\csname #1\endcsname
  \expandafter\let\csname oldend#1\expandafter\endcsname\csname end#1\endcsname
  \renewenvironment{#1}%
    {\linenomath\csname old#1\endcsname}%
    {\csname oldend#1\endcsname\endlinenomath}}
\newcommand*\patchBothAmsMathEnvironmentsForLineno[1]{%
  \patchAmsMathEnvironmentForLineno{#1}\patchAmsMathEnvironmentForLineno{#1*}}
\AtBeginDocument{%
  \patchBothAmsMathEnvironmentsForLineno{equation}%
  \patchBothAmsMathEnvironmentsForLineno{align}%
  \patchBothAmsMathEnvironmentsForLineno{flalign}%
  \patchBothAmsMathEnvironmentsForLineno{alignat}%
  \patchBothAmsMathEnvironmentsForLineno{gather}%
  \patchBothAmsMathEnvironmentsForLineno{multline}%
}

\newif\ifarxiv
\arxivtrue
\ifarxiv\fi

\begin{document}

\ifarxiv
\begingroup
\renewcommand\thefootnote{}
\footnotetext{Author accepted manuscript. Accepted for publication in the Journal of Spacecraft and Rockets. Copyright \copyright\ 2026 by the American Institute of Aeronautics and Astronautics, Inc. The U.S. Government has a royalty-free license to exercise all rights under the copyright claimed herein for Governmental purposes. All other rights are reserved by the copyright owner.}
\endgroup
\fi

\maketitle

\begin{abstract}
This paper presents the models and analyses for dynamic modeling and performance evaluation of future Venus aerobot systems at the Jet Propulsion Laboratory. This effort led to a novel flight mechanics simulation capability for scalable engineering analyses and design that captures full flight-chain dynamics, including inflated balloon envelopes, multiple tethered suspension configurations, multiple types of tether-suspended gondolas, towed instrumentation, and variable topology elements such as attaching/re-attaching drones. This framework enables comparative assessments of aerobot autonomous behavior in uncertain planetary atmospheric environments, from short-tethered payloads to multi-kilometer towed-body configurations. Two complementary tether dynamics approaches were implemented: the Lumped-Mass method and the recursive Decoupled Natural Orthogonal Complement (DeNOC) formulation. Aerodynamic effects are modeled for all components, and a stochastic wind environment represents atmospheric variability at the aerobot scale. 
\rev{Numerical studies validated the multi-tether framework by reproducing the dominant torsional frequency of Mojave Desert flight data to within about 20\%. Furthermore, for compatible single-tether configurations, the complementary DeNOC approach reduces computational complexity from $O(n^3)$ to $O(n)$ without compromising accuracy.} Additional contributions include a \rev{preliminary demonstration of trajectory-control feasibility} using actuated aerodynamic surfaces on towed bodies and the feasibility of in-flight rendezvous between the gondola and attaching/re-attaching drones used to sample the atmosphere.
\end{abstract}

\ifarxiv\clearpage\fi
\section*{Nomenclature}
\begin{multicols}{2}
\begin{description}
    \item[$A_t, E$] = tether area, m$^2$, and Young's modulus, Pa
    \item[$AR$] = aspect ratio
    \item[$\mathbf{C}$] = convective inertia matrix
    \item[$\mathbf{C}_{BI}$] = direction cosine matrix from $\mathcal{I}$ to $\mathcal{B}$
    \item[$C_D, C_L$] = drag and lift coefficients
    \item[$C_{f}, C_{n}$] = skin-friction and crossflow drag coefficients
    \item[$c$] = cable damping coefficient, N\,s/m
    \item[$d$] = cable or towed-body diameter, m
    \item[$e$] = Oswald efficiency number
    \item[$\underline{F}_{ext}$] = external forces, N
    \item[$\underline{F}_t, \underline{F}_d$] = tension and damping forces, N
    \item[$g$] = gravitational acceleration, m/s$^2$
    \item[$\mathbf{H}$] = generalized inertia matrix
    \item[$h_0, h_{eq}$] = initial and equilibrium balloon altitude, m
    \item[$\mathbf{J}$] = inertia matrix or tensor, kg\,m$^2$
    \item[$k$] = cable stiffness coefficient, N/m
    \item[$l_e, l_t$] = element and total tether length, m
    \item[$\mathbf{M}$] = generalized mass matrix
    \item[$M_{p}, M_{n}$] = parallel and normal Mach numbers
    \item[$m, m_{tot}$] = single body and total mass, kg
    \item[$\mathbf{N}$] = Natural Orthogonal Complement matrix
    \item[$n$] = number of tether elements or nodes
    \item[$\mathbf{q}$] = orientation quaternion
    \item[$R, m_a$] = balloon radius, m, and added mass, kg
    \item[$Re$] = Reynolds number
    \item[$S_{ref}$] = aerodynamic reference area, m$^2$
    \item[$\mathbf{T}_{ext}$] = external torque, N\,m
    \item[$\mathbf{t}, \dot{\mathbf{t}}$] = twist matrix and twist rate
    \item[$\mathbf{u}$] = generalized velocity matrix
    \item[$V_{b}$] = balloon volume, m$^3$
    \item[$\mathbf{V}_{rel}$] = velocity relative to the flow, m/s
    \item[$\mathbf{w}$] = wrench column matrix
    \item[$\underline{x}_{rel}$] = relative position of consecutive tether nodes, m
    \item[$z$] = altitude, m
    \item[$\alpha, \epsilon$] = angle of attack and downwash angle, rad
    \item[$\delta_r$] = rudder deflection angle, rad
    \item[$\mu$] = dynamic viscosity, Pa\,s
    \item[$\underline{\xi}$] = tether element rate of extension, m/s
    \item[$\rho$] = atmospheric density, kg/m$^3$
    \item[$\bm{\tau}$] = generalized forces matrix
    \item[$\phi, \theta, \psi$] = roll, pitch, and yaw angles, rad
    \item[$\bm{\omega}$] = body angular velocity, rad/s
\end{description}
\end{multicols}

\section{Introduction} \label{sec:intro}
\lettrine{V}{enus}, often described as Earth's twin due to its similar size, density, and bulk composition, presents a fascinating yet extreme environment for scientific study. Unlike Earth, however, Venus has experienced a runaway greenhouse effect, resulting in a dense atmosphere composed of 96.5\% CO$_2$, with surface temperatures exceeding 450$^\circ$C and atmospheric pressures approximately 91 times greater than those on Earth. These extreme conditions not only make Venus the hottest planet in the solar system but also provide a unique natural laboratory for investigating planetary atmospheres and the underlying mechanisms of climate change \cite{taylor2014}. 
Historically, Venus has fascinated planetary scientists. Between 1961 and 1984, over 40 missions were launched by the Soviet Union and the United States, including the pioneering Soviet \textit{Venera} program, which achieved the first soft landing on Venus and returned the first images of its surface \cite{surface_pictures}. NASA's Pioneer Venus (1978) and Magellan (1990–1994) missions further expanded our understanding by mapping surface topography and uncovering evidence of tectonic and volcanic activity, suggesting that Venus is a geologically active world \cite{smrekar1997large}. Nevertheless, the extreme surface conditions limited the operational lifetimes of landers to a few minutes or hours, while orbiters struggled to probe the lower atmosphere and penetrate persistent cloud layers, leaving many aspects of Venus's atmospheric chemistry, weather patterns, and surface-atmosphere interactions largely unexplored. Recent \rev{reports}, such as the \rev{contested} detection of phosphine gas (a potential biosignature) in Venus's clouds \cite{phosphineOriginal}\rev{, which independent analyses did not subsequently confirm \cite{villanueva2021, snellen2021}}, have reignited \rev{public} interest in this planet. \rev{Over the same period, several} missions \rev{have been selected or proposed}: NASA's VERITAS (Venus Emissivity, Radio Science, InSAR, Topography, and Spectroscopy) and DAVINCI (Deep Atmosphere Venus Investigation of Noble Gases, Chemistry, and Imaging) missions, set for launch in the 2030s, aim to map the surface and analyze atmospheric composition \cite{veritas_davinci}, while ESA's EnVision orbiter is designed to study geological activity and atmospheric processes \cite{envision2021}. However, \rev{these missions provide only remote sensing from orbit or brief atmospheric entry, so none can sustain in situ observation of the atmosphere itself. This gap motivates alternative} exploration strategies\rev{. One} of the most promising approaches is the use of autonomous aerostatic vehicles, known as aerobots \cite{jpl_venus_aerobot}\rev{, which operate for extended periods within the clement middle atmosphere, between the hostile surface and remote orbit}. Unlike traditional landers or orbiters, aerobots can float in the mid-upper atmosphere of Venus, around 52 km in altitude, where temperature and pressure conditions are similar to those on Earth. This concept, initially demonstrated by the Soviet VEGA-1 and VEGA-2 missions in the 1980s \cite{VEGA}, has gained renewed attention. NASA's Jet Propulsion Laboratory is currently leading efforts to develop a Venus \rev{aerobot} mission \rev{for extended operation at these altitudes}.
This paper presents the development of a novel flight simulation framework designed to support future Venus \rev{aerobot} missions. The framework serves as a critical tool for evaluating various system architectures and mission scenarios, providing insights into the complex dynamics of a flight chain that includes an inflated balloon, a gondola suspended by one or multiple tethers, and additional towed bodies. Within the proposed simulation framework, two complementary dynamic modeling approaches are employed: the Lumped-Mass method \cite{Tether_dynamics} and the Decoupled Natural Orthogonal Complement (DeNOC) technique \cite{SlidesRef6}. The primary distinction between these two approaches lies in the tether modeling; the Lumped-Mass method represents the tether as a sequence of point masses interconnected by springs and dampers, whereas the DeNOC models the tether recursively as a chain of rigid links.
These models accurately capture the intricate dynamics resulting from coupled interactions among the balloon, tether, and associated towed systems. The aerobot's motion is predominantly driven by aerodynamic forces exerted by the wind; therefore, aerodynamic modeling is implemented for both the tether and rigid bodies, complemented by a stochastic representation of the wind. For the balloon itself, drag, buoyancy, and added mass effects (representative of fluid-structure interactions) are also taken into account.
The developed simulation framework is used for predicting system performance and testing novel mission concepts, such as the use of towed atmospheric probes, which can extend the scientific reach of the mission by sampling lower atmospheric layers using kilometer-scale tethers. Additionally, the integration of an autonomous Micro Air Vehicle (MAV), capable of sampling a broader portion of the atmosphere thanks to its higher speed while still being able to follow the gondola, is considered. \rev{These mission concepts share a common aerostatic foundation but differ in topology, representing a progression of architectures of increasing technical complexity. The framework is built to span them all; these concepts fall into four generations of aerobot missions. A first-generation mission uses a basic aerobot that suspends a gondola beneath the balloon for in situ measurement. A second-generation concept lowers an instrument as a towed body on a kilometer-scale tether to reach the hot region below the clouds, whose length is set by the atmospheric wind shear. To steer the balloon without propulsion, a third-generation stratosail concept suspends an aerodynamic surface on a tether, exploiting the wind shear between two altitudes to produce a lateral guiding force. Finally, a fourth-generation surface sample collection concept, such as those explored in the Keck Institute for Space Studies (KISS) Venus In Situ Transfer and Analysis (VISTA) study \cite{VISTA2023}, requires a drone to rendezvous with the gondola after collecting material near the surface. Each of these represents a different flight chain topology, from a single suspended payload to a kilometer-scale towed body, a sail-driven cable, and an attaching drone within one framework, which constitutes the variable topology capability developed here.}
Thus, the main contributions of the paper can be summarized as follows: 
\begin{enumerate}
    \item A comparative evaluation of two dynamic modeling approaches (Lumped-Mass and DeNOC) for the dynamical analysis of tethered systems, demonstrating that DeNOC offers superior computational speed with accuracy, making it suitable for tether modeling.
    \item Demonstration of the feasibility of modifying the balloon trajectory with a sail suspended on a kilometer-scale tether, which exploits the wind shear between two altitudes to produce a guiding force, using a preliminary rudder-based controller.
    \item Demonstration of rendezvous capability between a small drone (MAV) and the gondola.
    \item Validation of simulation results accompanied by sensitivity analyses and experimental considerations to confirm the robustness and reliability of the developed modeling framework.
\end{enumerate}

The paper is organized as follows. Section~\ref{sec:Aeroverview} gives an overview of aerobot systems, dealing with their architecture and materials. Section~\ref{sec:Aerodm} addresses aerobot and operational environment modeling, introducing the two dynamic modeling approaches, the external forces acting on the system, and the stochastic wind model employed. Section~\ref{sec:Aerosim} gives insights into the framework architecture, presenting significant analyses and applications, i.e., the towing problem, with studies of system trajectory modifications using a sail and drone-based gondola rendezvous. Section~\ref{sec:Validation} proves the framework reliability through experimental and numerical validation and sensitivity analyses. Finally, Sec.~\ref{sec:conclusions} presents the conclusions and future studies.

\vspace{-6pt}
\section{Overview on Aerial Robots} \label{sec:Aeroverview}
\begin{figure*}[htpb]
    \centering
    \includegraphics[width=0.95\textwidth]{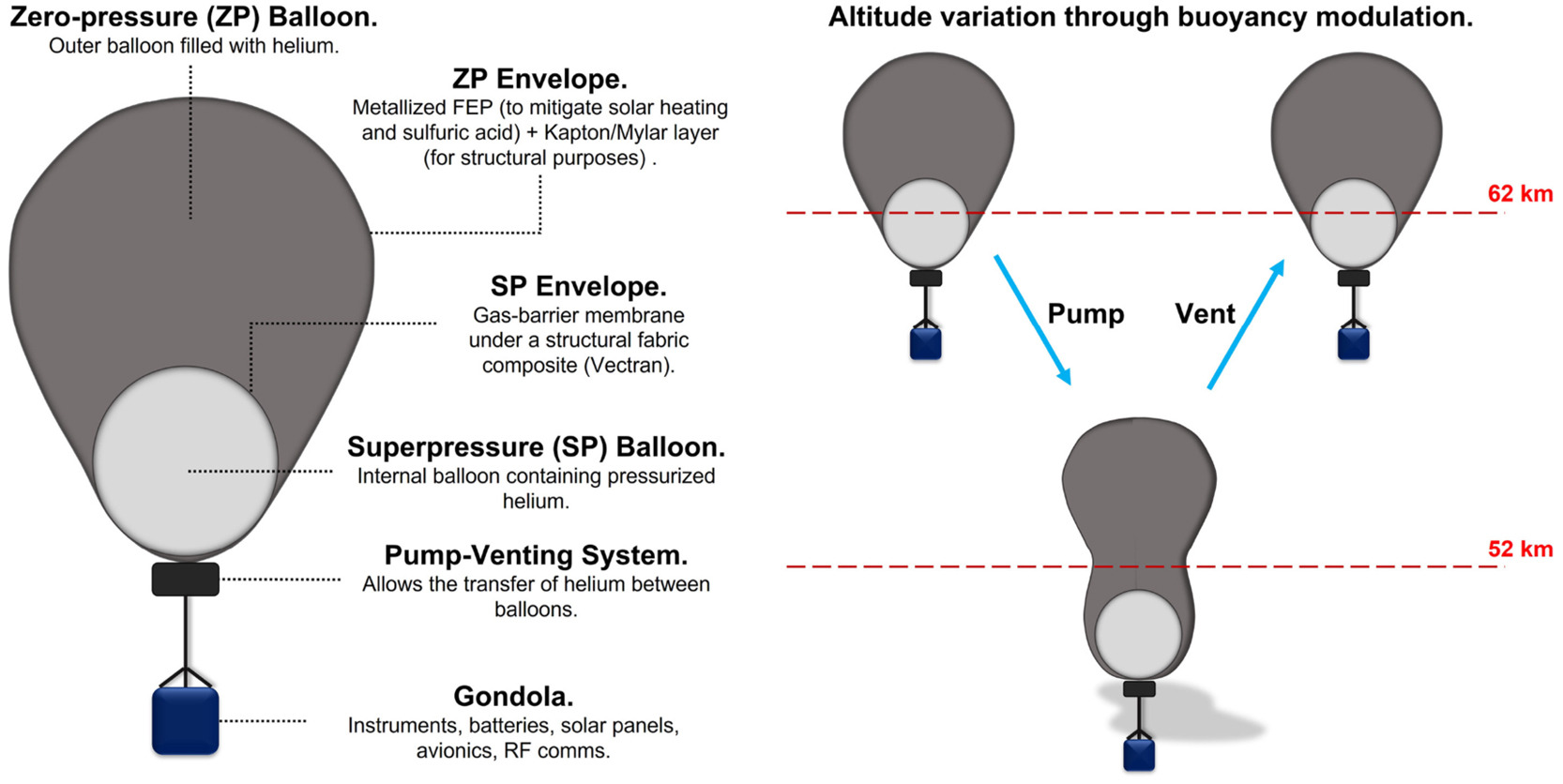}
    \caption{Pumped Helium reference architecture and operation, reproduced with author permission from \cite{PH}.}
    \label{fig:A_PH}
\end{figure*}

Aerobots, or aerial robots, offer a promising solution for exploring Venus's dense and hostile atmosphere \rev{from the clement conditions of the middle atmosphere}. These vehicles utilize buoyancy to maintain stable altitudes, making them ideal for scientific missions in extreme environments. The aerobot system is the combination of three main components: a balloon, tethers, and payloads. The balloon is filled with a lower-density gas such as helium to provide lift and maintain a stable altitude between 52 and \rev{62} km, where Venus temperatures and pressures are more manageable. The tethered suspension connects the balloon to the payload, which houses scientific instruments and control systems, enabling the aerobot to collect valuable atmospheric and surface data. Several aerobot architectures have been proposed to optimize performance and survivability in Venus's extreme conditions \cite{VenusAerobot,Balloon}. The Pumped Helium configuration, shown in Fig.~\ref{fig:A_PH}, is \rev{preferred for Venus missions because of its altitude control capabilities}. \rev{Buoyancy is modulated by transferring helium between the outer envelope and an inner pressurized reservoir. Because the outer envelope floats at the ambient pressure, its volume follows the helium it holds, whereas the reservoir is of nearly constant volume; pumping helium from the envelope into the reservoir therefore reduces the displaced volume and the net lift, producing descent, and venting it back increases them, producing ascent.} This architecture allows the aerobot to navigate a wide range of altitudes \rev{without ballast release, although its operational life remains limited by gradual helium loss \cite{Izraelevitz2025}}. Material selection is crucial for the aerobot's durability and performance. Helium is used for its low density, high lifting capacity, \rev{and chemical inertness.} The balloon is typically constructed with a metallized, vapor-deposited, Fluorinated Ethylene Propylene (FEP) layer bonded to a structural plastic material like Kapton or Mylar. The FEP layer offers resistance to sulfuric acid and reflects solar radiation, while the structural plastic provides strength and flexibility, reducing the risk of gas leakage and enhancing durability \cite{VFM}.

\noindent A notable reference prototype for the Venus \rev{aerobot} is the variable altitude aerobot developed by NASA's Jet Propulsion Laboratory and Aerostar LLC \cite{PH,VenusAerobot}. This prototype employs a two-part balloon system with an inner \rev{superpressure} balloon and an outer \rev{zero-pressure} balloon, facilitating efficient buoyancy modulation. The prototype, approximately one-third the scale of the intended mission balloon, measures about 4 meters in diameter. It incorporates advanced materials and manufacturing techniques to ensure resilience against Venus's harsh conditions, with the metallized FEP and structural plastic layers providing a robust envelope capable of withstanding solar heating and sulfuric acid exposure. \rev{To date, JPL and Aerostar have built three variable altitude prototypes, tested them against acid conditions, evaluated their helium retention performance \cite{Izraelevitz_IPPW_2025}, and flown one of them at the relevant atmospheric densities on Earth in Black Rock Desert, Nevada, to the target altitudes on Venus \cite{Izraelevitz2025,Izraelevitz2022}}.
\section{Aerobot dynamic modeling} \label{sec:Aerodm}
\begin{figure}[htpb]
    \centering
    \includegraphics[width=0.4\textwidth]{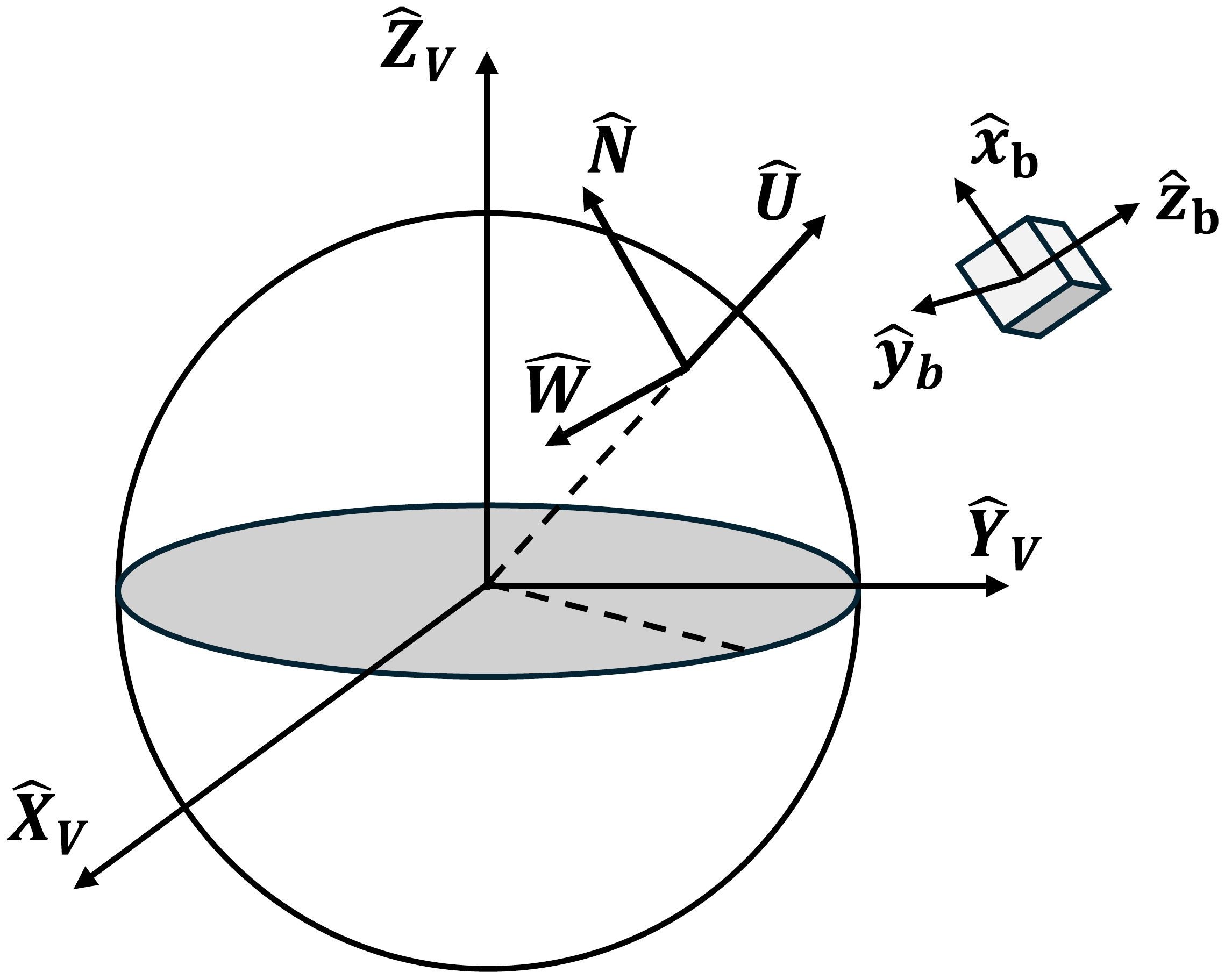}
    \caption{Reference frames.}
    \label{fig:RF}
\end{figure}

\rev{Herein, the balloon, gondola, and towed bodies are modeled as rigid bodies. The balloon is assumed fully inflated and spherical, with no transient inflation, and temperature effects on the dynamics are neglected. All studies consider a fully deployed system. The tether is represented with two alternative approaches, Lumped-Mass and DeNOC, detailed in the following sections. The modeling assumptions are summarized, with their effect on the results, in Sec.~\ref{subsec:assumptions_limitations}. The following notation is used:}
\begin{itemize}
    \item Unit vectors are represented with a hat: $\bm{\hat{a}}$
    \item Vectors are represented with underlined characters: $\underline{a}$
    \item Matrix of components of a vector $\underline{v}$ in the Cartesian Coordinate System $\mathcal{A}$ is defined by bold $\bm{v}^\mathcal{A}$ 
    \item Matrix of components of the inertia tensor $\underline{\underline{J}}_\mathcal{B}$ of body $\mathcal{B}$ in the Cartesian Coordinate System $\mathcal{A}$ is defined by bold $\bm{J}_\mathcal{B}^\mathcal{A}$ 
\end{itemize}
A local North-West-Up (NWU) reference frame (illustrated in Fig.~\ref{fig:RF} and denoted as \(x\), \(y\), and \(z\) in the plots of the next sections) is adopted as the inertial frame for dynamic modeling. This choice is justified by the aerobot's localized operational scale within Venus's atmosphere and the negligible impact of the planet's slow rotation over the mission's spatial and temporal scales. 

\subsection{Lumped-Mass}
\begin{figure}[htpb]
    \centering
    \includegraphics[width=0.55\textwidth]{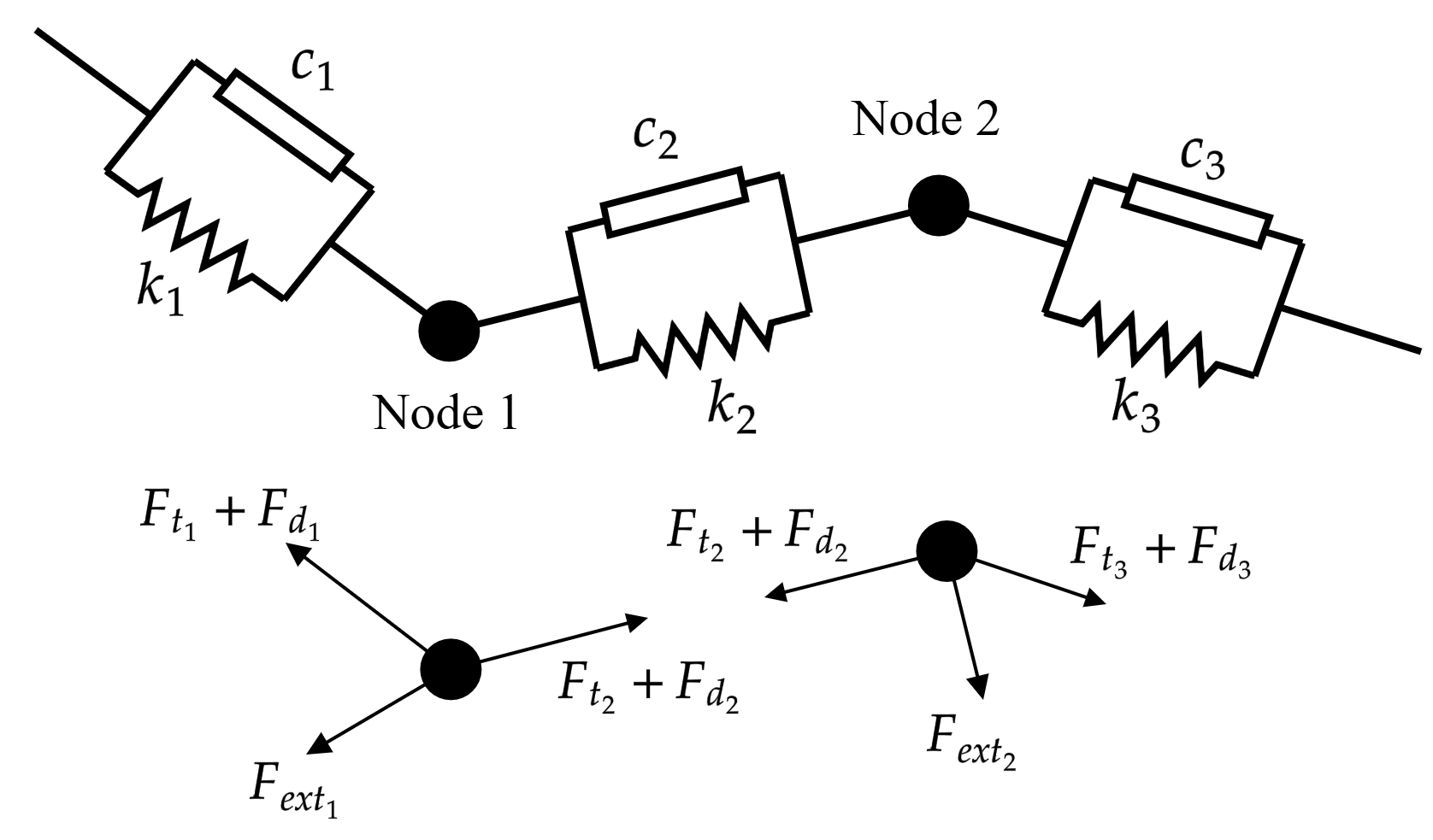}
    \caption{Kelvin-Voigt tether scheme \cite{Tether_dynamics}.}
    \label{fig:KelvinVoigt}
\end{figure}

The Lumped-Mass modeling is a state-of-the-art dynamical modeling approach for tethered systems. The method \cite{Cable_Modeling, Tether_dynamics} uses a Kelvin-Voigt representation that simplifies the continuous tether as a series of discrete point masses connected by massless springs and dampers, providing a manageable yet accurate representation of the system's dynamics as the number of masses increases and the distance between masses decreases, as shown in Fig.~\ref{fig:KelvinVoigt}. This section focuses on the Lumped-Mass modeling of the aerobot system, outlining the convention used for the simulation framework and the set of forces acting on the elements that constitute the system. 

\subsubsection{Tether Model}
\begin{figure}[htpb]
    \centering
    \includegraphics[width=0.35\textwidth]{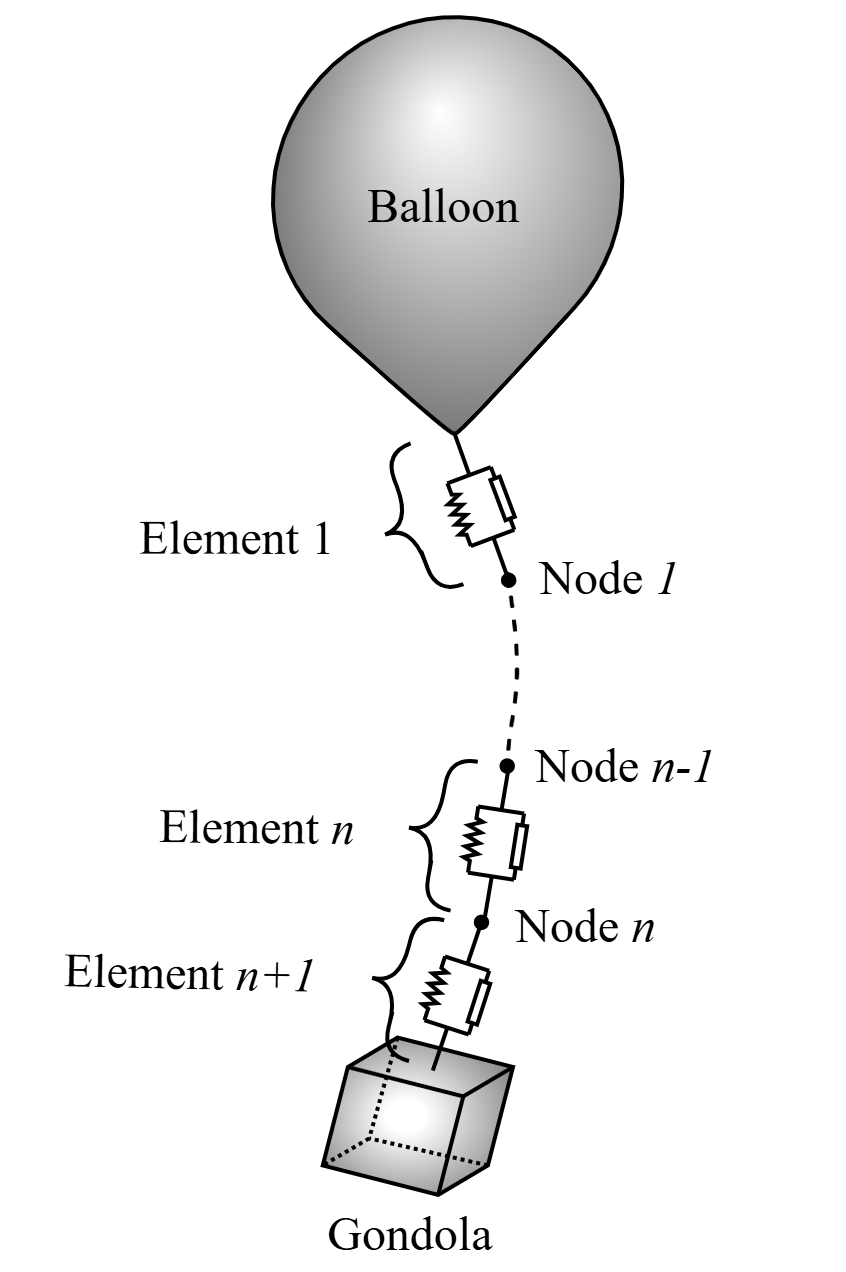}
    \caption{Aerobot Lumped-Mass modeling \cite{Tether_dynamics}.}
    \label{fig:A_LM}
\end{figure}

Using the Lumped-Mass approach, the tether is divided into $n$ point masses, also called nodes, \rev{interconnected by $n+1$ linear tether elements, the two end elements connecting the chain to two rigid bodies, as shown in Fig.~\ref{fig:A_LM}.} Each tether segment is modeled as a Kelvin-Voigt element, thus acting as a spring-damper system, and the mathematical model is detailed in \cite{Tether_dynamics}. The external forces ($\underline{F}_{ext}$), i.e., aerodynamics, act on the point mass. The tension ($\underline{F}_t$) and damping ($\underline{F}_{d}$) forces operate exclusively along the axis of each tether element defined in a three-dimensional space. Importantly, both the spring and damping forces are active only when the tether segment is under tension; they become zero when the segment is in compression. This approach ensures that the tether resists elongation but not compression, accurately reflecting the physical behavior of real tethers in such systems. These internal forces are defined using the parameters stiffness ($k$ [N/m]) and damping coefficient ($c$ [Ns/m]). The former is a function of Young's Modulus ($E$~[Pa]), the tether area ($A_t\text{[m$^2$]}$), and the total tether length ($l_t$ [m]) through the equation $k = \frac{EA_t}{l_t}$, while the damping coefficient $c$ is difficult to determine from the tether's basic material and structural properties~\cite{Tether_dynamics}. Following that reference, a representative value is adopted rather than derived, $c = 0.2$ Ns/m. Since the two parameters depend on the tether element length ($l_e\text{[m]}$), they are then computed as functions of the number of tether segments considered: $k_{e} = \frac{EA_t}{l_e}=k(n+1)$ and $c_{e}=c(n+1)$. Using the segment length at rest $l_e$ and the relative position vector between two consecutive nodes $\underline{x}_\text{rel} = \underline{x}_\text{i+1}-\underline{x}_\text{i}$, whose norm represents the length of the element at a certain time step, the tension force vector $\underline{F}_t$ of the tether element will be:
\begin{equation}
    \underline{F}_t = \left\{
    \begin{matrix}
     -k_e(|\underline{x}_\text{rel}|-l_e)\frac{\underline{x}_\text{rel}}{|\underline{x}_\text{rel}|} & 
     \text{if} \ |\underline{x}_\text{rel}|>l_e\\
      0 & \text{if} \ |\underline{x}_\text{rel}| \leq l_e \\
\end{matrix}
\right. 
 \end{equation}
To define the damping force in a three-dimensional space, it is first necessary to project the relative velocity vector between two consecutive nodes $\dot{\underline{x}}_\text{rel}$ onto $\underline{x}_\text{rel}$, since the damping force can only act along the tether element. This projection is done using 
\begin{equation}
 \dot{\underline{x}}_\text{proj} = \left( \dot{\underline{x}}_\text{rel} \cdot \frac{\underline{x}_\text{rel}}{|\underline{x}_\text{rel}|} \right) \frac{\underline{x}_\text{rel}}{|\underline{x}_\text{rel}|}
\end{equation}
\rev{This isolates the component of the relative velocity along the tether axis, so the damping acts only in the axial direction, consistent with a tether that resists axial extension but carries no transverse load.} To determine the rate of extension $\underline{\xi}$ of the element, it is important to consider if $\underline{\dot{x}}_\text{proj}$ is in the same direction as the relative position or opposite to it. This is determined using the following equation:
\begin{equation}
    \underline{\xi} = 
    \begin{cases}
        \underline{\dot{x}}_{\text{proj}} & \text{if } (\underline{x}_{\text{rel}} \cdot \underline{\dot{x}}_{\text{rel}}) > 0, \\
        0 & \text{if } (\underline{x}_{\text{rel}} \cdot \underline{\dot{x}}_{\text{rel}}) = 0, \\
        -\underline{\dot{x}}_{\text{proj}} & \text{if } (\underline{x}_{\text{rel}} \cdot \underline{\dot{x}}_{\text{rel}}) < 0.
    \end{cases}
    \label{eq:eps}
\end{equation}
The rate of extension obtained from Eq.~\eqref{eq:eps} can be used to express the damping force $\underline{F}_{d}$ of the tether segment as follows:
\begin{equation}
    \underline{F}_d = \left\{
\begin{matrix}
  -c_e\underline{\xi} & \text{if} \ |\underline{x}_\text{rel}|>l_e \\
  0 & \text{if} \ |\underline{x}_\text{rel}| \leq l_e
\end{matrix}
\right. 
\end{equation}
Both the tension force and the damping force are then expressed in the body or inertial Cartesian coordinate system based on the equation of interest. Each node in the Lumped-Mass model is composed of 6 states: the position and velocity of the node in three-dimensional space. The resulting system of equations will be highly nonlinear in the system's kinematic states.

\subsubsection{Rigid Bodies}
As mentioned earlier, the balloon, gondola, and \rev{any towed bodies, for example atmospheric probes,} are modeled using rigid body dynamics. Newton’s second law is applied to the translational motion, resulting in a set of second-order equations for each rigid body. The rotational motion is described using Euler’s equations, formulated in the body reference frame. Attitude kinematics are modeled using quaternions \cite{Quaternions}. In summary, the system of Ordinary Differential Equations (ODEs) governing the motion of each rigid body is expressed in vector form as:
\vspace{20pt}
\begin{equation}
\begin{cases}
\dot{\bm{r}}^{\mathcal{I}} = \bm{v}^{\mathcal{I}} \\
\dot{\bm{v}}^{\mathcal{I}} = \dfrac{\bm{F}_{\text{ext}}^{\mathcal{I}}}{m} \\
\dot{\boldsymbol{\omega}}^{\mathcal{B}} = (\bm{J}^{\mathcal{B}})^{-1} \left( \bm{T}_{\text{ext}}^{\mathcal{B}} - \boldsymbol{\omega}^{\mathcal{B}}_{\times} \left( \bm{J}^{\mathcal{B}} \boldsymbol{\omega}^{\mathcal{B}} \right) \right) \\
\dot{\bm{q}} = \dfrac{1}{2} \bm{q} \otimes \tilde{\boldsymbol{\omega}}, \quad \text{with } \tilde{\boldsymbol{\omega}} = [p, q, r, 0]
\end{cases}
\end{equation}
\noindent
where:
\begin{itemize}[label=-, itemsep=0pt, topsep=0pt]
    \item $\bm{r}^{\mathcal{I}}$: position vector of the rigid body's center of mass in the inertial frame;
    \item $\bm{v}^{\mathcal{I}}$: linear velocity in the inertial frame;
    \item $\bm{F}_{\text{ext}}^{\mathcal{I}}$: external force in the inertial frame;
    \item $m$: mass of the rigid body;
    \item $\boldsymbol{\omega}^\mathcal{B} = [p,q,r]^\top$: angular velocity in the body frame;
    \item $\boldsymbol{\omega}^{\mathcal{B}}_{\times} = \begin{bmatrix}
        0&-r&q\\r&0&-p\\-q&p&0
    \end{bmatrix}$: skew-symmetric matrix of the angular velocity;
    \item $\bm{T}_{\text{ext}}^{\mathcal{B}}$: external torque in the body frame;
    \item $\bm{J}^{\mathcal{B}}$: inertia matrix in the body frame;
    \item $\bm{q}$: orientation quaternion representing the rotation from the inertial frame $\mathcal{I}$ to the body frame $\mathcal{B}$;
    \item $\tilde{\boldsymbol{\omega}} = [p, q, r, 0]$: pure quaternion form of angular velocity.
\end{itemize}

\subsection{DeNOC}
The Decoupled Natural Orthogonal Complement (DeNOC) modeling approach is a robotics-based recursive method used for the dynamic modeling of multibody systems\rev{~\cite{SlidesRef6}}. It is particularly effective in reducing the computational complexity of such systems by decoupling the kinematic and dynamic equations, allowing for a more efficient calculation of the system's dynamics. DeNOC is implemented by exploiting the Space Robotics Tool (SpaRT) \cite{SpaRT_publication}, a MATLAB open-source modeling and control toolkit for mobile-based robotic multibody systems with kinematic tree topologies. Starting from the system Denavit-Hartenberg parameters, the software solves kinematics, differential kinematics, and dynamics problems, characterizing the aerobot motion in the Venusian environment.
However, the current version of SpaRT can dynamically model only systems with a tree-structured kinematic architecture. This represents a significant limitation for the SpaRT tool, which can therefore be employed only for simple single-cable configurations. \rev{In this work SpaRT proved effective for a single cable, reproducing the Lumped-Mass result at lower cost, but its restriction to tree topologies prevents it from representing closed kinematic chains such as multi-tether or bridle configurations. Extending the aerobot to those architectures therefore requires either augmenting the DeNOC formulation to admit closed loops, as presented in \cite{denoc_evolution}, or adopting a higher-fidelity multibody engine that handles them natively. The more complex architectures in this work are accordingly simulated with the Lumped-Mass model.}

\subsubsection{Aerobot DeNOC Modeling}
Representing the aerobot as a chain of rigid links, the gondola is considered the base block of the architecture; from it, the dynamics of the whole system is recursively solved. Following Fig.~\ref{fig:A_DeNOC}, the payload housing coincides with the base link $\mathcal{L}_0$; \rev{the tether is represented by the intermediate links $\mathcal{L}_1,\dots,\mathcal{L}_{n-1}$ connected by spherical joints; and the balloon is the last link $\mathcal{L}_n$}, the `end-effector' in the robotics naming convention.
\begin{figure}[htpb]
    \centering
    \includegraphics[width=0.45\textwidth]{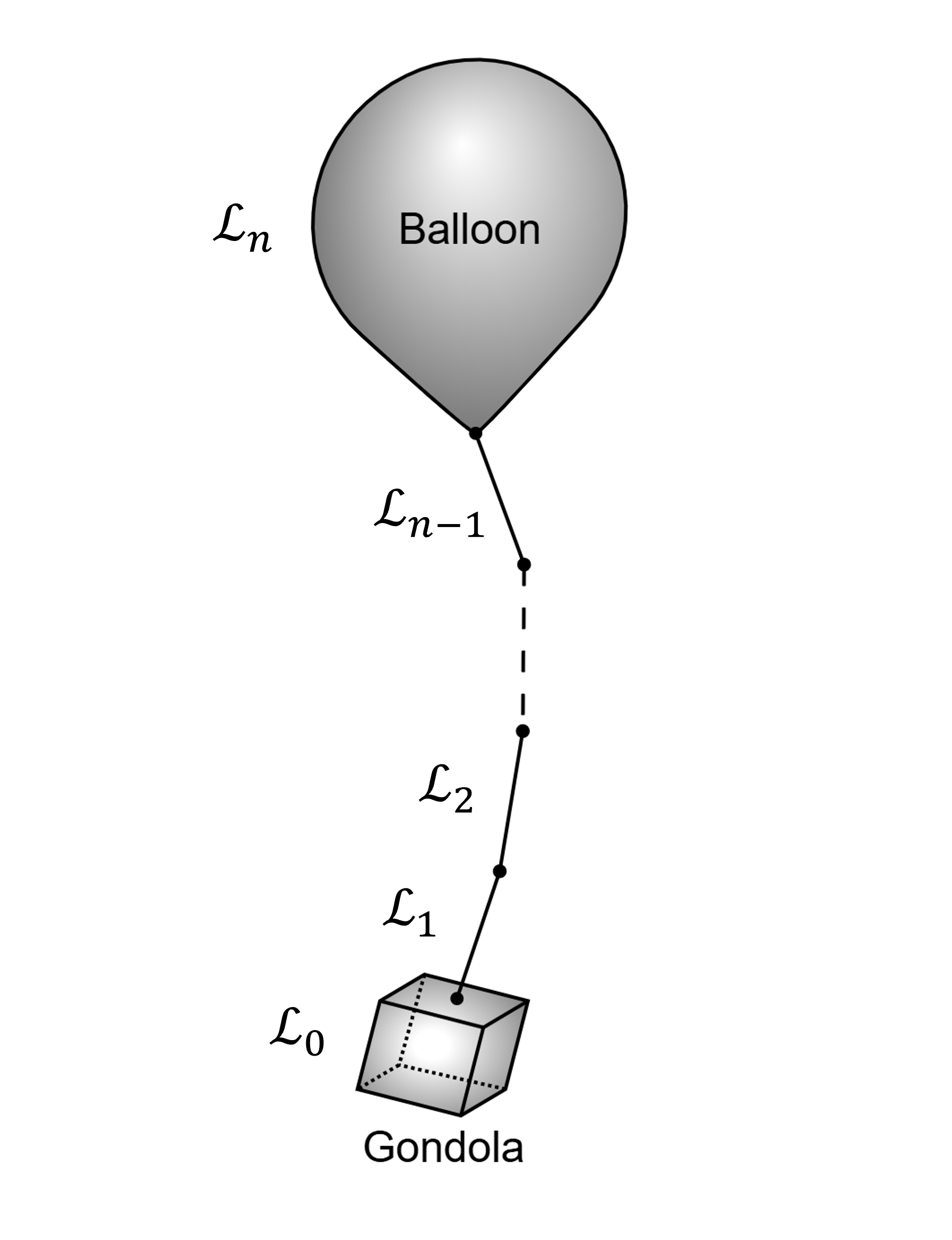}
    \caption{Aerobot DeNOC modeling.}
    \label{fig:A_DeNOC}
\end{figure}

\noindent Each tether link is assigned geometric and inertia characteristics representative of the actual tether. The balloon, a rigid sphere whose diameter is calculated after fixing an equilibrium height at which it should fly in the Venusian atmosphere, supports the \rev{gondola} via buoyancy force.
For this study, the tether model using the DeNOC approach does not implement elasticity. 

Given a multibody system consisting of \( n \) joints and \( n+1 \) links, the system's Newton-Euler equations for each link, expressed in the inertial Cartesian coordinate system, can be written \rev{using the notation introduced above}:
\begin{equation}
\begin{matrix}
\begin{cases}
    \bm{T}_{ext_i}^\mathcal{I} = \bm{J}_{\mathcal{B}_i}^\mathcal{I} \dot{\bm{\omega}}_{\mathcal{B}_i}^\mathcal{I} + \bm{\omega}_{\mathcal{B}_i\times}^\mathcal{I} \bm{J}_{\mathcal{B}_i}^\mathcal{I} \bm{\omega}_{\mathcal{B}_i}^\mathcal{I} \\
    \bm{F}_{ext_i}^\mathcal{I} = m_i \bm{\dot{v}}_i^\mathcal{I}
\end{cases}
\end{matrix}
\end{equation}
Note that the 3-by-3 inertia matrix $\bm{J}_{\mathcal{B}_i}^\mathcal{I}$ with respect to the center of mass of link i, projected in the inertial Cartesian coordinate system, is time varying. The following $6\times6$ matrix $\bm{M}_i$ and its derivative are defined:
\begin{equation}
    \bm{M}_i \eqdef
    \begin{bmatrix}
        \bm{J}_{\mathcal{B}_i}^\mathcal{I} & \bm{0}_{3\times3} \\
        \bm{0}_{3\times3} & m_i \bm{I}_{3\times3}
    \end{bmatrix}
    \qquad
    \dot{\bm{M}}_i =
    \begin{bmatrix}
        \bm{\omega}_{\mathcal{B}_i\times}^\mathcal{I} \bm{J}_{\mathcal{B}_i}^\mathcal{I} & \bm{0}_{3\times3} \\
        \bm{0}_{3\times3} & \bm{0}_{3\times3}
    \end{bmatrix}
\end{equation}
Thus, the Newton-Euler equations of motion for each link can be written in the following compact form:
\begin{equation}
    \bm{M}_i\dot{\bm{t}}_i + \dot{\bm{M}}_i\bm{t}_i = \bm{w}_i \; ,
\end{equation}
where, using the screw algebra notation \rev{from robotics}, external moment and forces can be encapsulated into a six-dimensional wrench column matrix $\bm{w}_i \in \mathbb{R}^6$, and the velocities into a twist matrix $\bm{t}_i \in \mathbb{R}^6$
\begin{equation}
    \bm{w}_i =
    \begin{bmatrix}
        \bm{T}_{ext_i}^\mathcal{I}, \bm{F}_{ext_i}^\mathcal{I}
    \end{bmatrix}^\top
    \qquad
    \bm{t}_i =
    \begin{bmatrix}
        \bm{\omega}_{\mathcal{B}_i}^{\mathcal{I}}, \bm{v}_i^{\mathcal{I}}
    \end{bmatrix}^\top
\end{equation}
Therefore, the equations of motion of the entire aerobot system can then be compactly written as follows:
\begin{equation}
\label{eq:DeNOC_Dynamics}
    \bm{M}\dot{\bm{t}} + \dot{\bm{M}}\bm{t} = \bm{w} \; ,
\end{equation}
where \( \bm{M} \in \mathbb{R}^{6(n+1)\times 6(n+1)} \) is the generalized aerobot mass matrix, containing information about the inertial properties of the links; \( \bm{t}, \dot{\bm{t}} \in \mathbb{R}^{6(n+1)\times 1} \) are, respectively, the system twist matrix and twist rate, containing the system links velocities and accelerations; \( \bm{w} \in \mathbb{R}^{6(n+1)\times 1} \) is the system wrench column matrix, a set of wrenches acting on the system that can be decomposed into a work-contributing \(\bm{w}^c\) and a non-work-contributing \(\bm{w}^n\) part. The Saha method \cite{SlidesRef6, SlidesRef5} within the DeNOC framework significantly reduces computational effort by enabling the construction of the Natural Orthogonal Complement (NOC), also known as the system Jacobian Matrix \( \bm{N} \in \mathbb{R}^{6(n+1)\times (6+n)} \). This matrix maps the `joint space' velocities to the velocities in the `operational space', collected in the twist matrix $\bm{t}$:
\begin{equation}
\bm{t}=\bm{Nu},
\end{equation}
where $\bm{u} = [\bm{\omega}_0^{\mathcal{I}}, \bm{v}_{0}^{\mathcal{I}}, \dot{q}_1, \dots,
\dot{q}_n]^\top \in \mathbb{R}^{6+n}$ is the generalized velocity matrix, $\bm{\omega}_0^{\mathcal{I}}$ and ${\bm{v}}_0^{\mathcal{I}}$ are the base-link velocities, and $\dot{q}_i$ are the joint speeds. The part of the wrenches that does not contribute to the total work of the system can be eliminated by pre-multiplying the transpose of the above matrix \( \bm{N}^\top\) to the equations of motion
\begin{equation}
   \bm{N}^\top(\bm{M}\dot{\bm{t}} + \dot{\bm{M}}\bm{t}) = \bm{N}^\top\bm{w}^c \; ,
\end{equation}
where it has been taken into account that $\bm{t}^\top\bm{w}^n=\bm{u}^\top\bm{N}^\top\bm{w}^n=\bm{0}$.
By substituting the expression of the system twist $\bm{t}$ and system twist-rate $\dot{\bm{t}}=\dot{\bm{N}}\bm{u} + \bm{N}\dot{\bm{u}}$ into Eq.~\eqref{eq:DeNOC_Dynamics}, it is possible to obtain the system equations of motion in the joint space, a mathematical representation of all possible configurations of a system in terms of its \(n\) joint variables, written in implicit form as:
\begin{equation}
  \bm{H}\dot{\bm{u}} + \bm{C}{\bm{u}} = \boldsymbol{\tau}  \; ,
\end{equation}
where \(\bm{H} \eqdef \bm{N}^\top\bm{MN} \in \mathbb{R}^{(n+6)\times (n+6)} \) is the system inertia matrix; \(\bm{C} \eqdef \bm{N}^\top(\bm{M\dot{N}+\dot{M}N}) \in \mathbb{R}^{(n+6)\times (n+6)} \) is the convective inertia matrix; \( \bm{u}, \dot{\bm{u}} \in \mathbb{R}^{(n+6)\times 1}  \) are, respectively, the system joint-space velocities and accelerations; and \( \boldsymbol{\tau} \eqdef \bm{N}^\top\bm{w} \in \mathbb{R}^{(n+6)\times 1} \) is the generalized force matrix. \rev{Forming $\bm{H}=\bm{N}^\top\bm{M}\bm{N}$ and $\bm{C}$ by direct dense matrix multiplication, and inverting $\bm{H}$ for forward dynamics, costs $O(n^3)$, the standard cost of multiplying or inverting matrices whose size scales with the number of links $n$. SpaRT avoids this by exploiting the block lower triangular factor $\bm{N}_l$ and block diagonal factor $\bm{N}_d$ of the NOC: since each link's velocity depends only on its neighbor, $\bm{H}$, $\bm{C}$, and $\boldsymbol{\tau}$ can be built and solved by recursions along the chain, giving $O(n)$ cost \cite{SlidesRef6}.}

\subsection{External forces}
This section introduces the external forces acting on the tether and the rigid bodies. These forces and the moments they can generate are expressed through $\bm{F}_\text{ext}^\mathcal{I}$ and $\bm{T}_\text{ext}^\mathcal{I}$ in the equations detailed in the previous sections, so they are eventually all defined in the inertial Cartesian coordinate system. The primary forces involved are aerodynamic and gravity forces, which affect both the tether and the rigid bodies. In addition to these forces, the balloon is subject to buoyancy and the added mass effect caused by unsteady aerodynamic forces, which occurs when a large object moves through a fluid \cite{Added_mass}. The added mass value is $m_{a}=\frac{2}{3} \rho \pi R^3$, where $R$ is the sphere radius and $\rho$ is the air density, which is added only to the body's inertia and not its weight so that $\sum \bm{F}_i^\mathcal{I} = (m_{b} + m_{a}) \bm{\dot{v}}^\mathcal{I}$. 
The buoyant force, described by Archimedes' principle, further influences the balloon. This force is given by $\bm{F}_{\text{b}}^\mathcal{I} = -\rho_{\text{air}}(z) V_{\text{b}} \bm{g}^\mathcal{I}$, where \(\rho_{\text{air}}(z)\) is the air density at altitude \(z\), \(V_{\text{b}}\) is the balloon displaced volume, and \(\bm{g}^{\mathcal{I}} = [0,\,0,\,-g]^\top\) \rev{with $g = 8.87$~m/s$^2$ is the gravitational acceleration in the inertial frame, so that the buoyant force points upward}. The lower density of helium compared to air allows the balloon to rise and keep the desired altitude. The balloon volume is fixed at the beginning of each simulation, and it depends on the fixed desired altitude ($z_{des}$) through the following relation:
\begin{equation}
    V_{b} = \frac{m_{tot}}{\rho_{air}(z_{des})},
\end{equation}
where $m_{tot}$\rev{, the total mass of the flight chain (balloon, tether, gondola, payload, and any towed bodies),} is known. 

\subsubsection{Aerodynamic Effects}
For the tether aerodynamics, the model used is explained in \cite{Tether_aerodynamics}. Typically, for discretized cables, aerodynamic forces are determined by calculating the drag generated on adjacent segments of the cable and then averaging the resulting force on the $j$th mass. Specifically, the drag force acting on the $j$th mass is calculated based on its velocity and the orientation of the $(j-1)$th cable segment. The accuracy of this approximation improves as the number of segments increases, particularly when the cable exhibits significant curvature. Each tether segment is an inclined cylinder, where the lift and drag coefficients are given by
\begin{equation}
    \left\{
    \begin{matrix}    
    C_{D_j} = C_{f_j} + C_{n_j} \sin^3\theta_j \\
    C_{L_j} = C_{n_j} \sin^2 \theta_j \cos\theta_j
    \end{matrix}
    \right.
\end{equation}
where the skin-friction ($C_{f_j}$) and crossflow drag coefficients ($C_{n_j}$) are taken to be
\begin{equation}
\begin{matrix}
C_{f_j} = \left\{ 
    \begin{matrix}
    0.038-0.0425M_{p_j}, & & M_{p_j}<0.4 \\ \\
    0.013+0.0395(M_{p_j}-0.85)^2, & & M_{p_j} \geq 0.4
    \end{matrix}
    \right. \\
C_{n_j} = 1.17+\frac{M_{n_j}}{40}-\frac{M_{n_j}^2}{4}+\frac{5M_{n_j}^2}{8}
\end{matrix}
\end{equation}

where $M_{p_j}$ and $M_{n_j}$ are the Mach numbers parallel and normal to the $j$th cable segment, respectively. \rev{These coefficients follow the crossflow decomposition for an inclined cylinder~\cite{Tether_aerodynamics}: the flow component normal to the segment sets the crossflow drag $C_{n_j}$ and the tangential component the skin friction $C_{f_j}$, so the two depend separately on $M_{n_j}$ and $M_{p_j}$. The relations are empirical, evaluated per segment at each instant, and assume small cable curvature within each segment.} The angle of attack of the $j$th segment may be calculated from
\begin{equation}
    \cos\theta_j = 
    \frac{-\underline{x}_{\text{rel}_j} \cdot \underline{v}_j}
    {|\underline{x}_{\text{rel}_j}|\,|\underline{v}_j|}
\end{equation}
where $\underline{x}_{rel_j}$ is the actual relative position between the top and the bottom of the $j$th segment, and $\underline{v}_j$ is the velocity of the $j$th segment center of mass. The unit vectors defining the directions of the lift and drag vectors are
\begin{equation}
    \hat{\bm{e}}_D = -\frac{\underline{v}_j}{|\underline{v}_j|}
\end{equation}
\begin{equation}
    \hat{\bm{e}}_L = 
    -\frac{(\underline{v}_j \times \underline{x}_{\text{rel}_j}) \times \underline{v}_j}
    {\left| (\underline{v}_j \times \underline{x}_{\text{rel}_j}) \times \underline{v}_j \right|}
\end{equation}
Hence, the lift and drag vectors may be written as
\begin{equation}
    \bm{F}_j^\text{drag} = \frac{1}{2} \rho_j C_{D_j} L_{s_j} d |\underline{v}_j|^2 \hat{\bm{e}}_D
\end{equation}
\begin{equation}
    \bm{F}_j^\text{lift} = \frac{1}{2} \rho_j C_{L_j} L_{s_j} d |\underline{v}_j|^2 \hat{\bm{e}}_L
\end{equation}
where $d$ and $L_{s_j}$ are the cable diameter and length, and $\rho_j$ is the density of the air at the altitude of the $j$th lumped mass. Finally, the total aerodynamic force in the $j$th mass, expressed in the inertial Cartesian coordinate system, is given by $\bm{F}_j^a = \bm{F}_j^\text{drag}+\bm{F}_j^\text{lift}$.
For the balloon and all other rigid bodies, except the sail introduced in Sec.~\ref{subsubsec:sail_model}, only drag is considered; thus, lift is neglected and no aerodynamic moment is taken into account. The aerodynamic forces are applied at the body's center of mass, where the center of pressure coincides with the center of mass. Each body may have a different drag coefficient; for the balloon, the drag coefficient is considered Reynolds number-dependent \cite{Data_Correlation_for_Drag_Coefficient_for_Sphere}:
\begin{equation}
        \begin{matrix}
        C_{d_{sphere}} = \frac{24}{Re} + \frac{2.6(\frac{Re}{5})}{1+(\frac{Re}{5})^{1.52}} + \frac{0.411(\frac{Re}{2.63 \times 10^5})^{-7.94}}{1+(\frac{Re}{2.63 \times 10^5})^{-8}} + \frac{0.25(\frac{Re}{10^6})}{1+(\frac{Re}{10^6})}
        \end{matrix}
\end{equation}
At low Reynolds number, the equation will become the expression of the creeping flow $C_{d_{sphere}}=24/Re$. Meanwhile, at higher Reynolds numbers, the equation will represent a plateau at $C_{d_{sphere}} \approx 0.14$. Around $Re = 2 \times 10^5$, there is a transition phase with the formation of a turbulent boundary layer, where the flow is separated. \rev{The balloon Reynolds number depends on the relative flow and varies across the simulated conditions, from near the drag crisis at $\mathrm{Re} = 2 \times 10^5$ at low relative speed to the order of $10^6$ and above for stronger relative flow. This correlation is empirical and assumes a smooth rigid sphere.} The drag is modeled using the equation $\bm{F}^{drag} = - \frac{1}{2} \rho_\text{air}(z) ||\bm{V}_\text{rel}|| C_d S_\text{ref} \bm{V}_\text{rel}$,
where $\rho_{air}(z)$ is the air density at altitude $z$, $\bm{V}_{rel}$ is the relative velocity of the body with respect to the flow, $C_d$ is the drag coefficient, and $S_{ref}$ is the reference area. 

\subsection{Atmospheric Model}
Understanding the thermodynamic properties of Venus's atmosphere is crucial for accurately modeling the aerobot's dynamics. The Venusian atmosphere is predominantly composed of carbon dioxide (96.5\%), with traces of nitrogen (3.5\%) and other gases, including sulfur dioxide \cite{taylor2014}. For the purposes of this study, the atmosphere is simplified to consist solely of carbon dioxide to allow the use of the Sutherland formula for calculating atmospheric dynamic viscosity $\mu(T) = \mu_0 \left(\frac{T}{T_0}\right)^{1.5} \frac{T_0 + S}{T + S}$,
where \( \mu_0 = 1.370 \times 10^{-5} \) Ns/m\(^2\) at a reference temperature \( T_0 = 273 \) K, and \( S \) is the Sutherland constant, set at 277 K for carbon dioxide \cite{sutherland}.
The viscosity is a critical parameter in determining the Reynolds number, which, in turn, affects the aerodynamic behavior of the aerobot. The model for atmospheric density, pressure, and temperature used in the simulations is derived from the Venus Climate Database \cite{Atmosphere_Model_Ref1,Atmosphere_Model_Ref2,Atmosphere_Model_Ref3}. This database provides discrete values of the relevant parameters across different altitudes, which are linearly interpolated to obtain continuous profiles. Pressure is not considered in this work, whereas density and dynamic viscosity are essential for defining the aerodynamic forces at various altitudes. At each latitude, the wind assumes deterministic values that depend on altitude, and these are used to determine the relative velocity required to compute the aerodynamic forces. Given the small temporal scales and low velocities involved, the latitude in this study is assumed constant at 45°. \rev{The wind is treated as deterministic in all analyses except the dedicated case study of Sec.~\ref{sec:stochastic}, where the stochastic model of the next section is used.}

\subsection{Stochastic Wind Model}\label{subsec:wind_model}
\rev{The stochastic wind model captures the probabilistic character of atmospheric gusts for aerobot response studies~\cite{wind_model}. The wind speed and direction are each modeled as a weighted superposition of Ornstein-Uhlenbeck processes, whose parameters are fitted to the autocorrelation function (ACF) and probability density function (PDF) of measured wind data. Each component is an Ornstein-Uhlenbeck process, the solution of the stochastic differential equation}
\begin{equation}
\mathrm{d}X = -\alpha X\,\mathrm{d}t + \sigma\,\mathrm{d}W ,
\end{equation}
\rev{where $\alpha$ is the decay rate, $\sigma$ the noise intensity, and $\mathrm{d}W$ increments of a Wiener process. Driven by this white noise and integrated forward in time, $X(t)$ is a random Gaussian series with an exponentially decaying autocorrelation set by $\alpha$; taking $\sigma = \sqrt{2\alpha}$ makes each component unit-variance, so the weights alone set the mix. The coefficients are chosen by fitting the ACF of the measured wind with a weighted sum of such components,}
\begin{equation}
R_X(\tau) = \sum_{i=1}^{n} a_i\, e^{-\alpha_i \tau} \cos(\omega_i \tau) ,
\end{equation}
\rev{where $\tau$ is the time lag, $a_i$ the weights, $\alpha_i$ the decay rates, and $\omega_i$ the oscillation frequencies of the components; the damped-oscillatory terms reduce to decaying exponentials when $\omega_i = 0$, as in the present case. This fit does not itself produce a wind signal: it only sets the coefficients of the superposition, which is then integrated to generate a Gaussian series whose autocorrelation matches $R_X(\tau)$ by construction. Because this series is Gaussian whereas the measured wind is not, a memoryless transformation is applied to reshape its marginal distribution to the measured PDF while approximately preserving the correlation structure, yielding the wind speed series $v$. The horizontal wind components follow as $v_x = v\cos\theta$ and $v_y = v\sin\theta$, with $\theta$ the wind direction. The realism of the model is quantified in \cite{wind_model} by the root mean square error and the coefficient of determination ($R^2$) of the ACF fit and by the reproduction of the measured PDF; as empirical wind measurements are not yet available for Venus, the fit relies on terrestrial flight data. In the aerobot simulation a precomputed zonal realization ($v_x$) is applied as a prescribed disturbance, so the present case provides a preliminary capability to assess the response to wind gusts rather than a fully coupled Venus wind field.}
\section{Framework Analyses and Case Studies} \label{sec:Aerosim}
The novel simulation framework, developed in MATLAB, combines the SpaRT tool for implementing the DeNOC approach with custom libraries created by the authors for the Lumped-Mass formulation. Numerical integration is performed with MATLAB’s adaptive ODE solvers, primarily \texttt{ode113} for non-stiff DeNOC propagations and \texttt{ode15s} for stiff Lumped-Mass cases. The choice of propagator depends on the system parameters and the specific simulation scenario. The wind is assumed to be deterministic in all subsequent analyses, with stochastic effects considered only in Sec.~\ref{sec:stochastic}. Relevant analyses and applications are presented in the next sections.

\subsection{Modeling Approaches Comparison} \label{subsec:approachescomp}
\begin{figure}[htbp]
  \centering
  \begin{subfigure}[b]{0.48\linewidth}
    \centering\includegraphics[width=\linewidth]{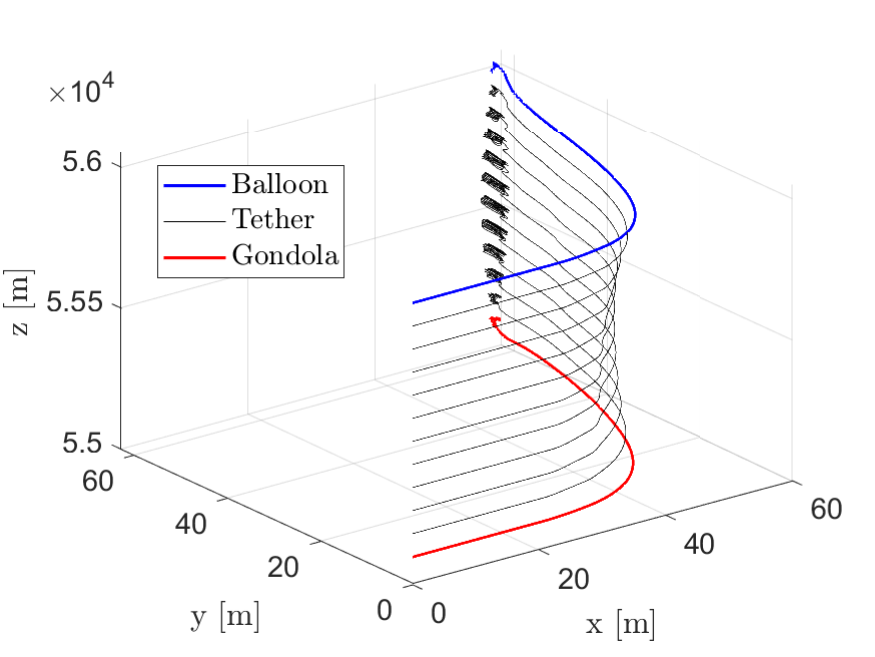}
    \caption{Lumped-Mass}
    \label{fig:LM_trajectory}
  \end{subfigure}\hfill
  \begin{subfigure}[b]{0.48\linewidth}
    \centering\includegraphics[width=\linewidth]{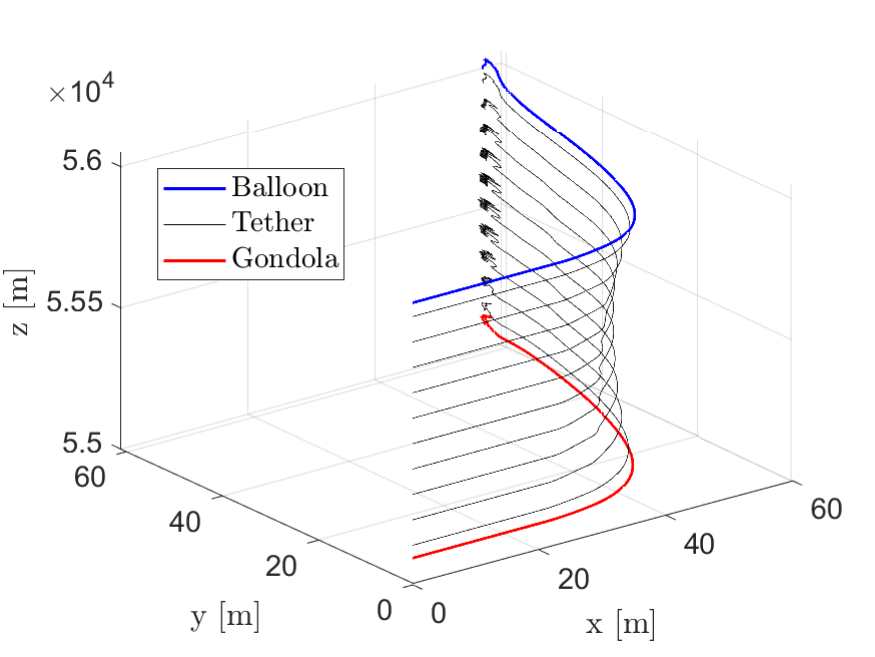}
    \caption{DeNOC}
    \label{fig:DeNOC_trajectory}
  \end{subfigure}
  \caption{System trajectory for the step-gust test case: Lumped-Mass and DeNOC models.}
  \label{fig:trajectory_comparison}
\end{figure}

One of the primary objectives of this study is to compare the performance of two different modeling approaches: Lumped-Mass model and DeNOC. The comparison is executed using a test case involving a $900$ m tether discretized with $10$ masses and a starting altitude of $56000$ m, equal to the system's equilibrium altitude. The system is subjected to step gusts in different directions to assess the dynamic response. These wind gusts consist of a step gust in $x$ direction $w_x = 5$ m/s from $10$ to $20$ s; a step gust in $y$ direction $w_y = 3$ m/s applied between $18$ and $35$ s; and a step gust in $z$ direction of $w_z = 5$ m/s from $50$ to $60$ s. Neither added mass for the balloon nor torsional response for the cable has been considered in this test case. \rev{The trajectories from the two models agree closely (Fig.~\ref{fig:trajectory_comparison}): over the run the gondola position differs by 4.5~m RMS and at most 6.2~m, about 6.5\% of the 95~m peak excursion. The difference is almost entirely vertical (RMS 4.5~m), while the horizontal components agree to within about 0.2~m, since the axial stretch is carried only by the elastic Lumped-Mass tether and not by the rigid DeNOC links. The largest difference occurs after the gust intervals, as the elastic tether relaxes.}

\subsection{Computational Performance Study}
\begin{figure}[htbp]
  \centering
  \begin{subfigure}[b]{0.48\linewidth}
    \centering\includegraphics[width=\linewidth]{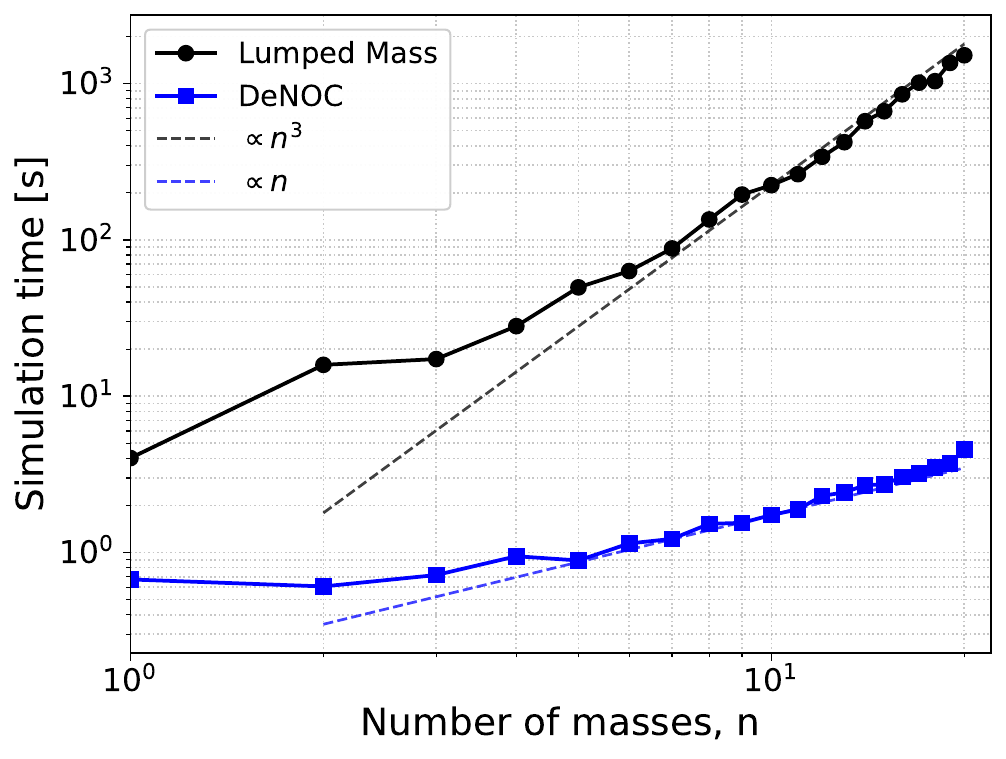}
    \caption{Varying number of masses}
    \label{fig:perf_n_m}
  \end{subfigure}\hfill
  \begin{subfigure}[b]{0.48\linewidth}
    \centering\includegraphics[width=\linewidth]{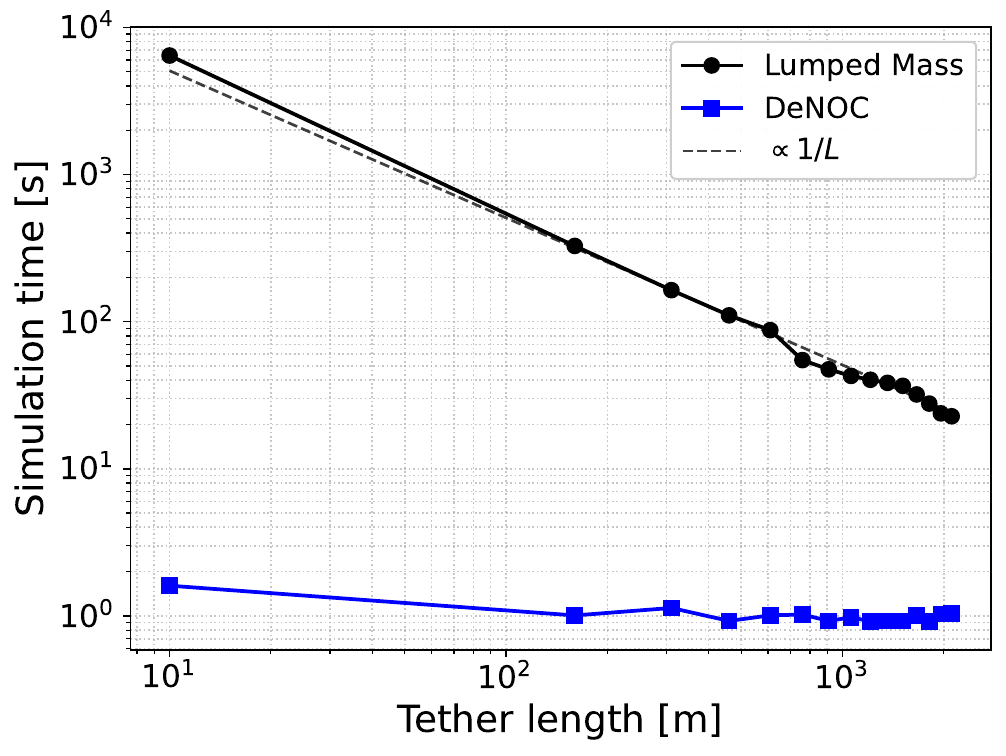}
    \caption{Varying tether length}
    \label{fig:perf_t_l}
  \end{subfigure}
  \caption{Performance study: simulation time for the Lumped-Mass and DeNOC models.}
  \label{fig:performance_study}
\end{figure}

A performance study is conducted to analyze \rev{how the simulation time of the two models scales with the tether discretization and length}. Two test cases are considered: (i) varying the number of elements constituting the tether from $1$ to $20$, while keeping the tether length constant at $1000$ m (Fig.~\ref{fig:perf_n_m}); (ii) varying the length of the tether from \rev{$10$} m to \rev{$2500$} m, while keeping the number of masses constant at $5$ (Fig.~\ref{fig:perf_t_l}). \rev{All timings are measured on the same workstation, an Intel Core Ultra~7 165H with 32~GB of RAM, running MATLAB with identical solver settings and tolerances for both models, so the comparison reflects only the modeling approach.}
The Lumped-Mass method has computational complexity $O(n^3)$, where $n$ is the number of elements constituting the system. In contrast, the DeNOC method demonstrated a computational complexity of $O(n)$, making it more efficient for larger systems. \rev{The reference slopes in Fig.~\ref{fig:perf_n_m} confirm these scalings, the Lumped-Mass cost approaching the $n^3$ line and the DeNOC cost the $n$ line at larger $n$.} \rev{The tether-length study isolates a different effect: at a fixed number of elements, a shorter tether has shorter and therefore stiffer segments, which raise the natural frequencies and force the adaptive solver to take smaller steps, so the Lumped-Mass cost rises for shorter tethers, scaling approximately as $1/l_t$; the DeNOC model, being rigid and non-stiff, is essentially independent of tether length.} The comparison and performance study highlighted the potential of DeNOC for modeling the aerobot and tethered systems in general. Although the DeNOC model does not account for the elasticity of the tether, it successfully captures the macroscopic dynamic behavior of the system, making it a rapid and effective tool for preliminary mission studies. \rev{The two models are therefore complementary: DeNOC gives an independent $O(n)$ check of the tether dynamics and a fast tool for preliminary studies on tree topologies, while the Lumped-Mass model, being elastic and able to represent closed loop topologies, is used for the multi-tether cases of Sec.~\ref{subsec:experimental_validation}.}

\subsection{Aerobot Trajectory Control}\label{subsec:aerobot_trajectory_control}
\begin{figure}[htpb]
    \centering
    \includegraphics[width=0.5\textwidth]{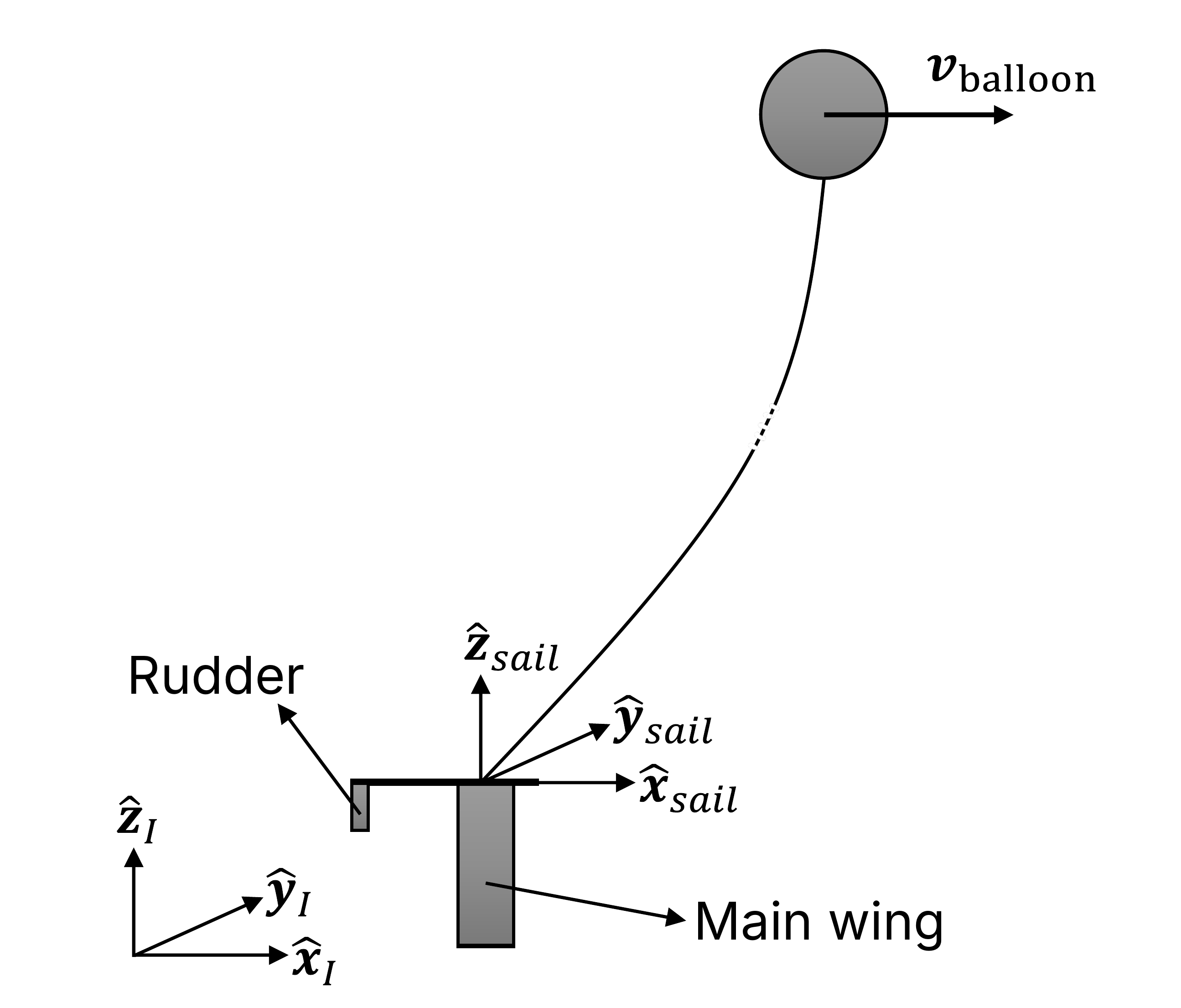}
    \caption{Scheme of the system used for changing the balloon trajectory.}
    \label{fig:TrajChanging}
\end{figure}

\rev{The versatility of the framework allows studying kilometer-scale tethered architectures, with tether lengths from 900~m to 10000~m and a probe at the bottom end. The balloon floats at high altitude, where the conditions resemble Earth's and the material requirements are less demanding, while the probe operates lower, in more extreme conditions. For such a long tethered system, the trajectory of the balloon and of the whole chain can be guided by a sail attached at the bottom end,} which exploits the wind shear between two altitudes to produce a lateral guiding force. \rev{The sail model and its control are described next.} In past years, studies were done at NASA's Jet Propulsion Laboratory on Earth's applications of a lateral control mechanism for stratospheric platforms \cite{Stratosail}. We adopted this concept to exploit the changing wind patterns at different heights to generate passive lateral control forces on a balloon, employing a particular aerodynamic structure attached to the balloon via a tether. The lifting device connected to the end of the tether takes advantage of the variation of the wind velocity with altitude. The winds used for this purpose are the zonal winds, which are stronger than the meridional winds on Venus. This lateral control mechanism leads to interesting applications on Venus since it has an atmospheric super-rotation, where the atmosphere rotates faster than the planet itself. \rev{The mechanism requires the zonal wind to differ between the balloon and the sail altitudes, a condition the Venus wind profile satisfies.} \rev{The control acts as a chain: because the zonal wind varies with altitude, the sail meets a flow different from the wind at the balloon; the wing generates a horizontal lift; this lift puts the tether in tension and transmits the force to the balloon, translating the whole system; and the rudder sets the wing angle of attack, and thus the lift, to steer toward the target latitude.} In this way, it would be possible to cover a broader range of atmosphere for a scientific Venus mission, avoid hazards, and reach targets. The magnitude of the trajectory control will depend on the relative sizes of the balloon and the sail design, with the air density and the magnitude of wind velocity between the two altitudes. A simplified representation of the system is shown in Fig.~\ref{fig:TrajChanging}.

\subsubsection{Mathematical Model for the Sail}\label{subsubsec:sail_model}
\begin{figure}[t]
	\centering
	\includegraphics[width=10cm]{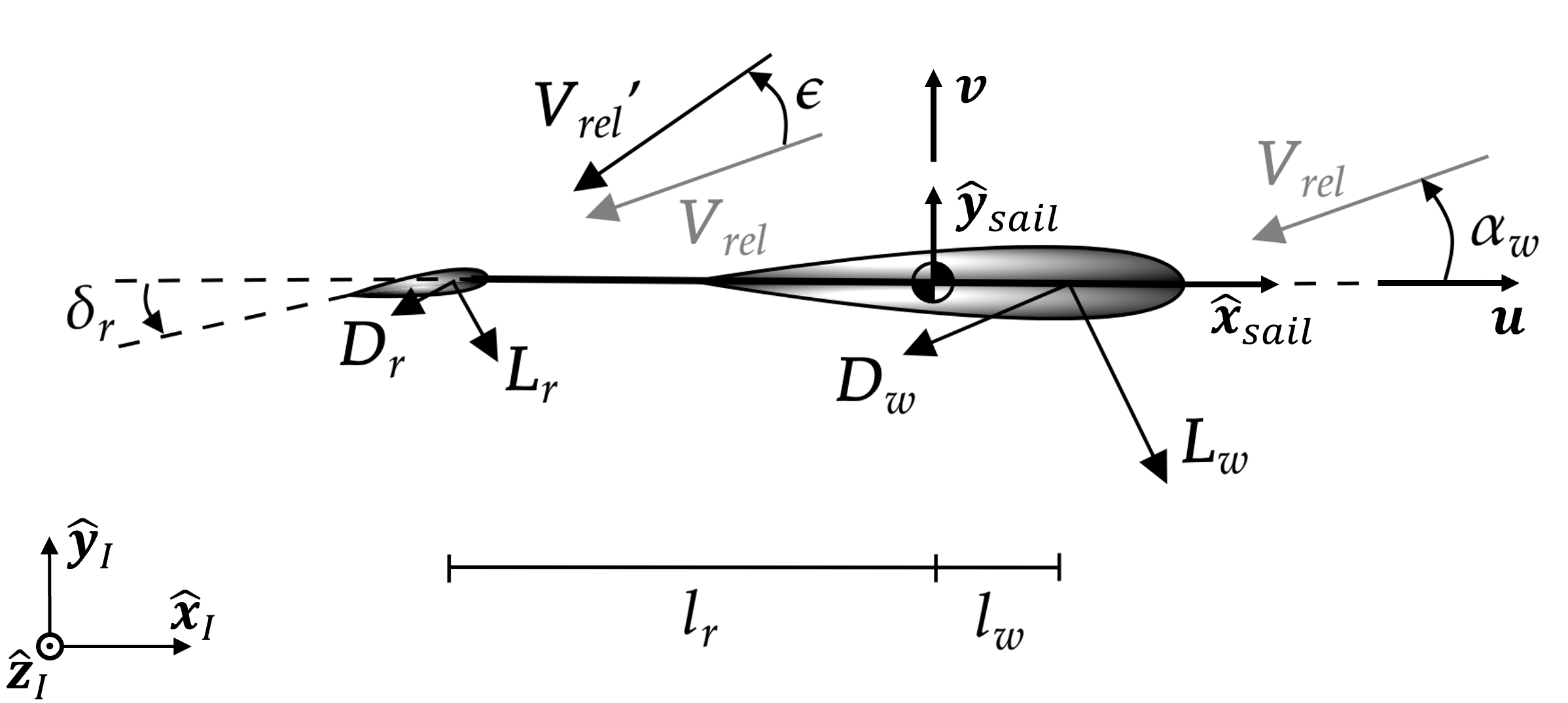}
	\caption{Sail flight mechanics.}
	\label{fig:SailFlightMechanics}
\end{figure}

In this section, a more detailed explanation of all the forces involved in the sail system and its dynamics~\cite{Sail_Dynamics} is given. The system that comes into play is shown in Fig.~\ref{fig:TrajChanging}, where a sail reference frame is defined, also called body reference frame in this section. One of the first assumptions is the consideration of symmetric profiles for both the rudder and the main wing, meaning the aerodynamic moment coefficient is equal to zero, $C_m = 0$.
The angle of attack of the main wing is calculated using the sail velocities in the body reference frame $\alpha_w = atan \left( \frac{v}{u} \right)$, where $u$ and $v$ are the velocities along the x-axis and y-axis in the body reference frame, as shown in Fig.~\ref{fig:SailFlightMechanics}.
The lift coefficient for both the main wing and the rudder is considered linear with the angle of attack, and it is written in the first approximation as $C_L = 2 \pi \alpha$\rev{, with $\alpha$ the angle of attack of the surface considered, $\alpha\equiv\alpha_w$ for the wing and $\alpha \equiv \alpha_{r}$ for the rudder}.
The drag force is considered only for the main wing and neglected for the rudder. The drag coefficient is nonlinear with the lift coefficient $C_L$, such that $C_D = C_{D_0} + \frac{C_{L}^2}{\pi \ AR \ e}$. \rev{This is the drag polar of the wing, a constant term $C_{D_0}$, depending on the shape, plus an induced term that grows with the square of the lift coefficient, with $(\pi\,AR\,e)^{-1}$ fixed by the aspect ratio $AR$ and the Oswald efficiency $e$.} Lift and drag forces can be seen in Fig.~\ref{fig:SailFlightMechanics}. We need to identify the wind reference frame to define aerodynamic forces in the body reference frame. Then, to rotate those forces in the body reference frame, a direction cosine matrix is needed, and this matrix is defined using the angle of attack that occurs both for the main wing and for the rudder. These forces are expressed in the body frame as Eq.~\eqref{eq:sail_aerodynamic_forces}.
\begin{equation}
\label{eq:sail_aerodynamic_forces}
\begin{matrix}
    {\textbf{L}}^{\mathcal{B}} = \frac{1}{2} \rho_{\text{air}}(z) ||{\textbf{V}}_{\text{rel}}||^2 C_{L}  S_{\text{ref}} \hat{{\mathbf{i}}}_b , & & 
    {\textbf{D}}^{\mathcal{B}} = - \frac{1}{2} \rho_{\text{air}}(z) ||{\textbf{V}}_{\text{rel}}||^2 C_{D}  S_{\text{ref}} \hat{{\mathbf{j}}}_b
\end{matrix}
\end{equation}

The force that guides the system through the Venusian atmosphere is best described in the inertial reference frame as the vectorial sum between ${\textbf{L}}^{\mathcal{I}}$ and ${\textbf{D}}^{\mathcal{I}}$. A rotation using direction cosine matrices is needed for the definition of lift and drag in the inertial reference frame. Only the projections of the lift and drag force onto the inertial axes are considered since the primary goal is to alter the latitude of the system. For the rudder angle of attack calculation, the definition of a downwash angle $\epsilon$ is necessary. The downwash angle in aerodynamics refers to the downward airflow direction behind a lifting surface, like a wing, caused by the lift generation. It is a critical factor influencing the stability and control of the sail, impacting the effectiveness of control surfaces and overall flight performance. The downwash angle depends on the distance between the main wing trailing edge and the rudder leading edge, but this dependence is neglected for this study. Thus, the rudder angle of attack is computed as $
\alpha_{r} = \alpha_w - \delta_{r} + \epsilon$, 
where $\epsilon \approx \frac{2C_{L_w}}{\pi AR}$.
For this study, the following parameters are used: \(AR = 5\), which represents the aspect ratio for both the main wing and rudder; \(S_{\text{wing}} = 3 \ \text{m}^2\), which represents the main wing surface area; \(e = 0.7\), which represents the Oswald efficiency number, typically between 0.7 and 0.85; \(l_w = 0.5 \ \text{m}\), which represents the distance between the sail's center of mass and the main wing's aerodynamic center; \(l_r = 4 \ \text{m}\), which represents the distance between the sail's center of mass and the rudder's aerodynamic center. This is a preliminary study of the feasibility of using a sail to change the trajectory. Another important aspect to discuss is the rotation of the sail about the $x_b$ (x-axis in the body reference frame), also called roll angle, because the lift has a moment arm with respect to the point where the tether is attached. \rev{This rotation tilts the lift out of the horizontal plane, so the horizontal component available to guide the system decreases and a larger lift is required for the same lateral force. This is a second order effect on the guiding force; capturing it would require the sail roll dynamics and the tether moment arm, beyond this preliminary feasibility study, and it is left to future work. The same roll limitation, together with aerodynamic stall, was quantified by Yoder et al.~\cite{Sail_Dynamics}, who report guiding velocities of the order of a few meters per second, sufficient for most Venus latitudes; the present work demonstrates the sail-driven tethered system within the variable topology framework.}

\subsubsection{Aerodynamic Considerations}
\rev{The neutral point is a relevant design parameter for the sail. It} refers to the point on an aircraft where the pitching moment does not change with changes in the angle of attack. It is a key parameter in determining the longitudinal stability of an aircraft, as it represents the balance between the aerodynamic forces acting on the aircraft's lifting and control surfaces. \rev{The position of the neutral point relative to the center of mass sets the sail stability and the control effort.} If the neutral point is behind the center of mass, closer to the rudder, the system would be aerodynamically unstable, dynamically faster, and need more control effort. Instead, if the neutral point is in front of the center of mass, the sail would be aerodynamically stable but with slower dynamics. The best compromise is to have the neutral point as close as possible to the center of mass. More aerodynamic considerations will be done in the following studies.

\subsubsection{Trajectory Control Using a Proportional Controller}\label{sec:control_law}
\begin{figure}[htbp]
	\centering
	\includegraphics[width=8cm]{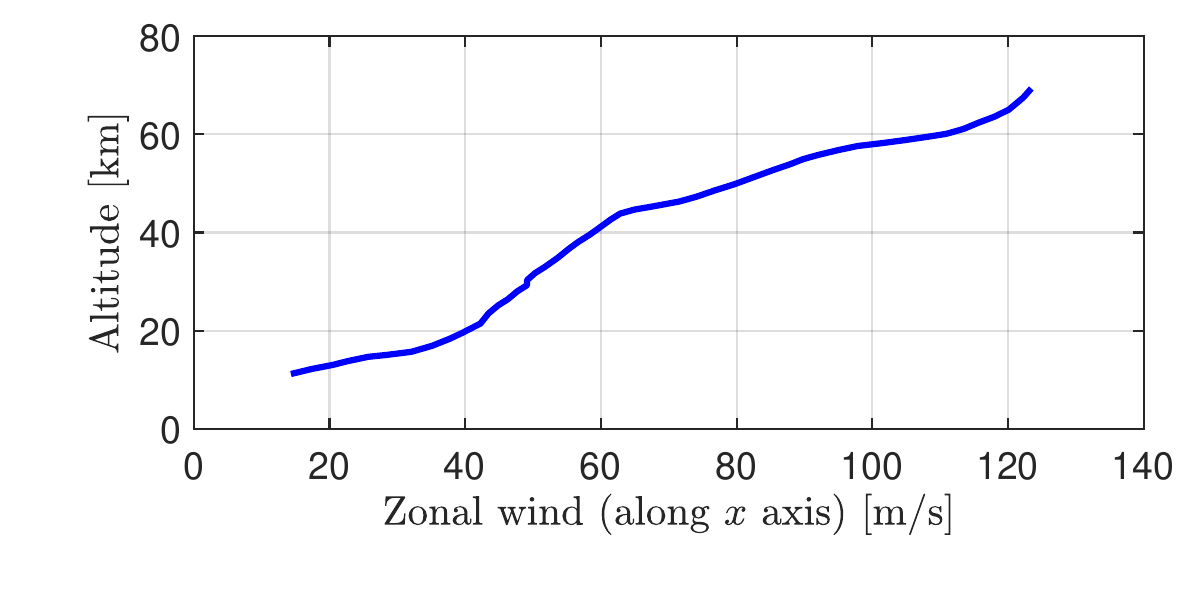}
	\caption{Venus zonal wind.}
	\label{fig:zonal_wind}
\end{figure}

\begin{figure}[h]
  \begin{subfigure}[b]{0.49\textwidth}
    \centering
    \includegraphics[width=\linewidth]{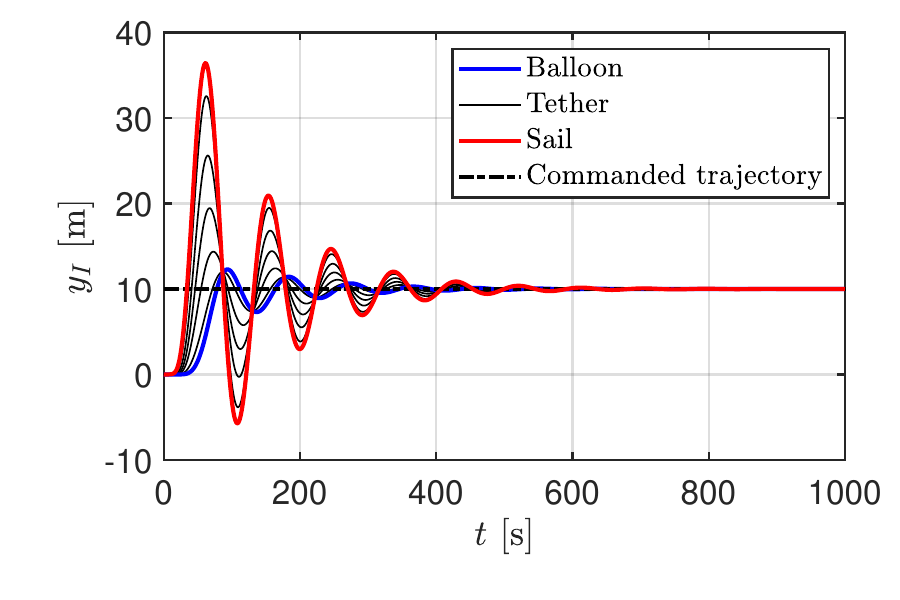}
    \caption{System response}
    \label{fig:sail_response_proportional_controller}
  \end{subfigure}%
  \hfill
  \begin{subfigure}[b]{0.48\textwidth}
    \centering
    \includegraphics[width=\linewidth]{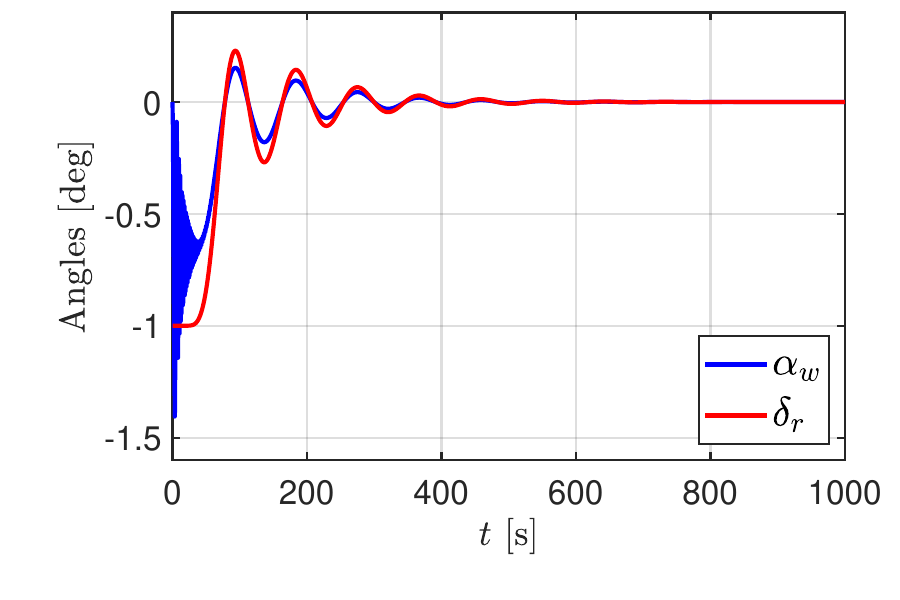}
    \caption{Aerodynamic angles}
    \label{fig:angles_Proportional_controller}
  \end{subfigure}
  \caption{Balloon trajectory control using a sail: system response and aerodynamic angles over the same run.}
  \label{fig:sail_proportional_controller}
\end{figure}

We adopted a simple proportional controller to control the rudder deflection \rev{$\delta_r$} shown in Fig.~\ref{fig:SailFlightMechanics}. The rudder lift will be necessary to generate an angle of attack on the main wing that will drive and guide the entire system toward the target latitude.
The elementary control law used is the following:
\begin{equation}
\delta_{r} = K_p (y_{c} - y) \; ,
\end{equation}
where $y_{c}$ and $y$ represent the commanded latitude and the actual latitude, respectively. From a first guess, the proportional gain is 
$K_p = - \frac{0.1 \ \pi}{180} \ \mathrm{rad/m}$. We point out that, in this case, the latitude is just an example because a North-West-Up reference frame is implemented and not a Venus-centered reference frame. The purpose of this study is to demonstrate the feasibility of controlling the balloon's trajectory by utilizing the sail concept on Venus. Given all the essential considerations before, a case study is presented. In this case study, only the zonal wind acting along the x-axis with the intensity varying with the altitude, shown in Fig.~\ref{fig:zonal_wind}, is considered. The tether has length $l_t = 2$ km with a target latitude of $y_{c} = 10$ m. 
The simulation showed that the system tracks the commanded trajectory, albeit with some oscillations due to the used control law. The system response is shown in Fig.~\ref{fig:sail_response_proportional_controller}. The involved aerodynamic angles, particularly the main wing angle of attack and the rudder angle, are reported in Fig.~\ref{fig:angles_Proportional_controller}. These angles assume reasonable values because they are in a proper range, below the stall threshold.

This study is preliminary, and, if needed, a more detailed analysis using a Venus-Centered Reference Frame can be conducted. For the following studies, it will be of interest to try involving the winds in all directions and adding other terms to the controller to make it a PID (proportional-integral-derivative) controller to reduce the oscillations and steady-state errors. Another feasible way to guide the balloon would be using a full-left, full-right, and centered switch for the guiding force. In this way, if, for example, there is a need to move the balloon toward the right, the rudder angle will be controlled to have the maximum guiding force in the right direction to move the system in that direction. It is possible to have the maximum guiding force by leveraging the lift magnitude to be the maximum, and the rudder must be controlled to make the angle of attack work near the stall.

\subsection{Autonomous Drone Rendezvous}
\rev{A further application is an autonomous flying vehicle that approaches the system, representative of a sample-return vehicle launched from the surface in a rendezvous scenario. This vehicle is a MAV taken from the literature~\cite{Drone_Dynamics1,Drone_Dynamics2,Drone_Dynamics3}, coupled with either the Lumped-Mass or the DeNOC tether model; the results below use the Lumped-Mass model.} \rev{A drone can extend the sampling reach of the aerobot, either descending toward the higher pressure and temperature region near the surface or circling the gondola to sample a broader portion of the atmosphere. This section studies the tracking and following of the towed system by such a drone. Simulating it exercises the variable topology capability of the framework, since the drone is a body that joins the flight chain in flight, and shows that the tether and gondola states can drive an external guidance and control model; this complements the feasibility study of the long tethered cable driven by a sail treated in the previous subsections.} To simulate the problem, a Simulink model \cite{Drone_Dynamics1,Drone_Dynamics2,Drone_Dynamics3} is leveraged. The drone performs the rendezvous with the gondola using a direct pursuit guidance strategy, which drives the relative position coordinates between the two vehicles to zero. The study is conducted using the system represented in Fig.~\ref{fig:TrajChanging}, where a sail is leveraged to alter the trajectory by changing the rudder angle and proving that the drone can follow it.
\begin{figure}[htbp]
  \centering
  \begin{subfigure}[b]{0.65\textwidth}
    \centering
    \includegraphics[width=\linewidth]{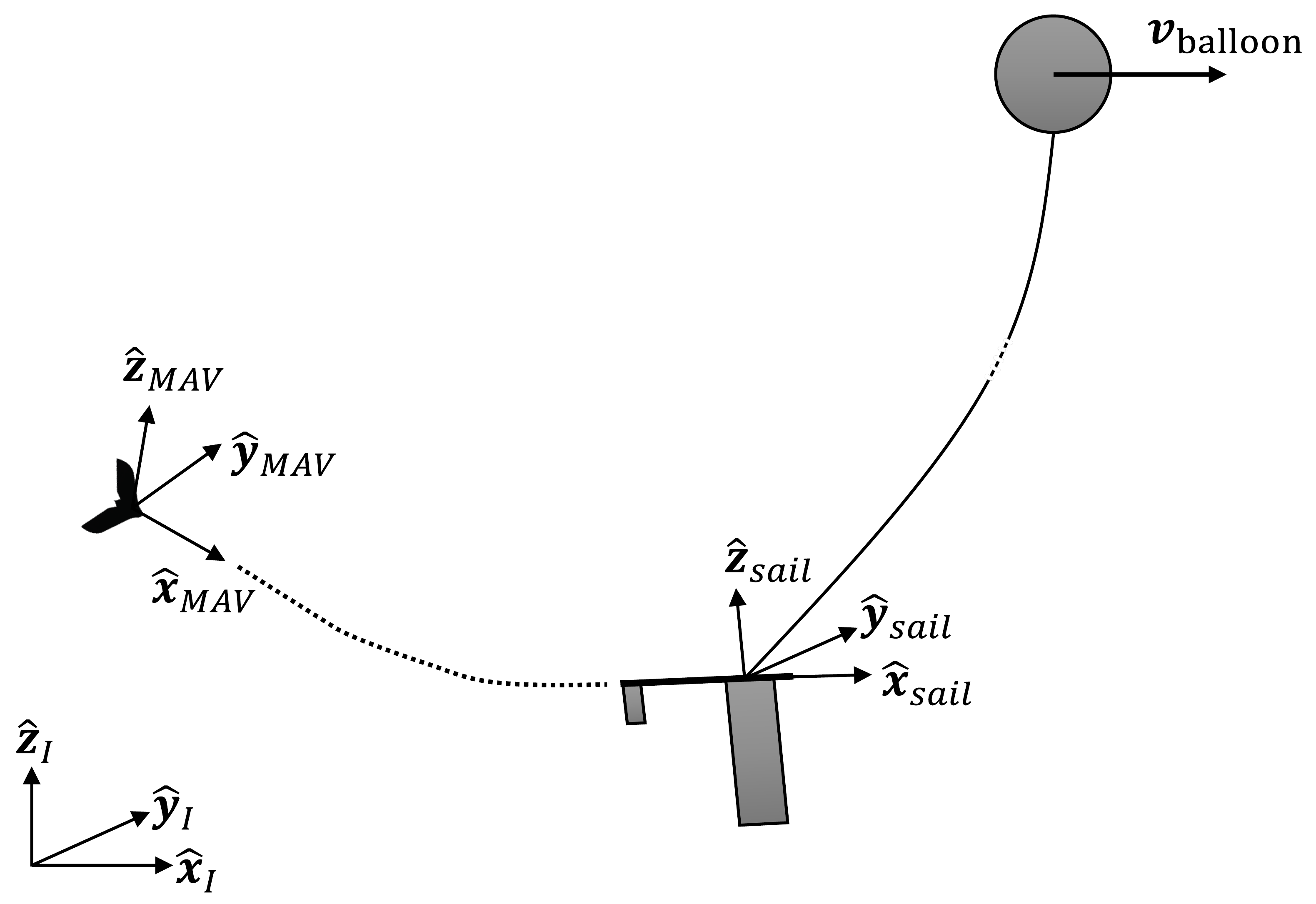}
    \caption{Conceptual scheme}
    \label{fig:towing_analysis_drone}
  \end{subfigure}%
  \hfill
  \begin{subfigure}[b]{0.35\textwidth}
    \centering
    \scalebox{1.0}{
\begin{tikzpicture}
    \node (towed) [block] {\small Towed body states};
    \node (drone) [block, below of=towed, yshift=-0.5cm, align=center] {\small Drone dynamics with Guidance \& Control Algorithm};
    \node (drone_states) [block, below of=drone, yshift=-0.5cm] {\small Drone states};
    
    \node (label1) [above of=towed, yshift=0.3cm, align=center] {\small Lumped-Mass/ \\ \small DeNOC simulation};

    \draw [arrow2, ->] (label1.south) -- (towed.north);
    \draw [arrow1, ->] (towed.south) -- (drone.north);
    \draw [arrow1, ->] (drone.south) -- (drone_states.north);
 
\end{tikzpicture}
    }
    \caption{Data-flow logic}
    \label{fig:simulator_with_drone}
  \end{subfigure}
  \caption{Drone integration in the Venus Aerobot simulation framework: physical scheme and data-flow logic.}
  \label{fig:drone_integration}
\end{figure}
The drone interacts with the drogue in the paper taken as a reference \cite{Drone_Dynamics1}. Herein, however, the drone does not interact with the towed body. Figure~\ref{fig:simulator_with_drone} shows the logic followed for the drone integration. First, a simulation with either the Lumped-Mass or the DeNOC approach is run to obtain the states from the numerical integration. Once the states are generated, they are input into the Simulink model.
Then, \rev{the} drone parameters used for the initial conditions and the dynamics and guidance algorithm are read from an external file and input as a structure in the Simulink model. A constant time step integrator is used for the ODE integration since the gondola states listed before are given in the output with a constant time step.

\subsubsection{Drone Chasing the Gondola}
\begin{figure}[htbp]
	\centering
	\includegraphics[width=11cm]{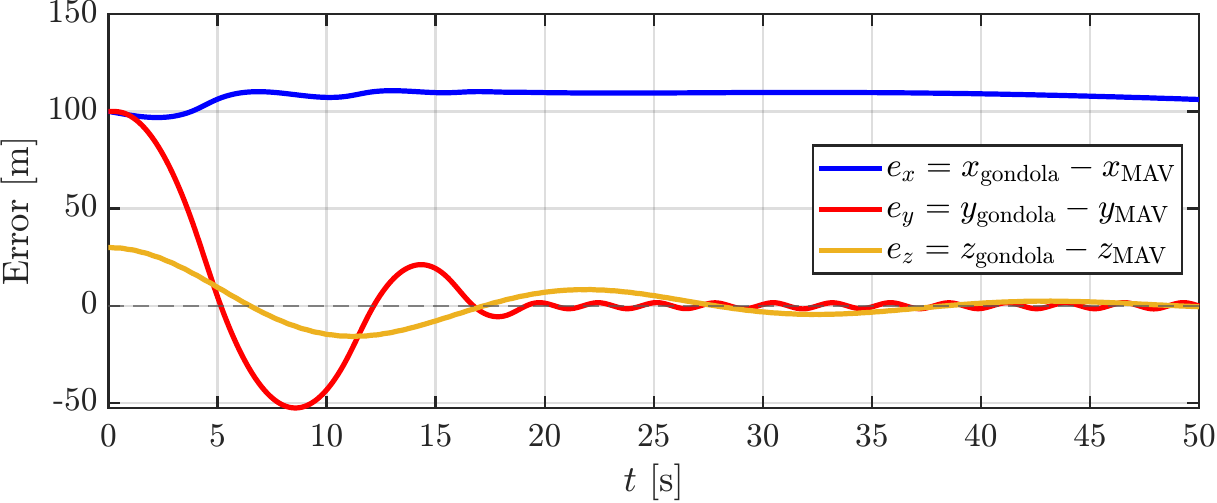}
	\caption{MAV tracking error relative to gondola.}
\label{fig:error_time}
\end{figure}

This section presents a case study where a sail replaces the gondola to change the trajectory at a specific time using a constant rudder angle to prove that the drone can chase the gondola trajectory. For this case study, there is one tether with length 2 km, and the rudder angle is described by a step function, which is 0$^\circ$ until 10 s and 1$^\circ$ between 10~s and 50~s. The difference between the position coordinates of the drone and the gondola over time is plotted to prove that the drone correctly follows the gondola while changing direction. The drone has a starting point not coincident with the gondola starting point at $t=0$ s, to ensure a nonzero error at the beginning. The error decreases with time along the inertial y and z coordinates. For the x inertial coordinate, instead, the error tends to a constant value, meaning the drone follows the gondola with a distance offset and is ready to start the docking maneuver, which is not considered in this study. The errors in the coordinates are shown in Fig.~\ref{fig:error_time}.
A change from the North-West-Up reference frame to the North-East-Down reference frame for the gondola coordinates is needed to leverage the Simulink model.

\rev{These results confirm that a drone can be added to the system and made to follow the gondola. Depending on its task, it could descend toward the surface or circle the gondola to collect atmospheric samples. Its higher speed and maneuverability let it keep pace with the gondola and reach a broader portion of the atmosphere.}

\subsection{Stochastic Wind Case Study}\label{sec:stochastic}
\begin{figure}[htbp]
	\centering
	\includegraphics[width=8cm]{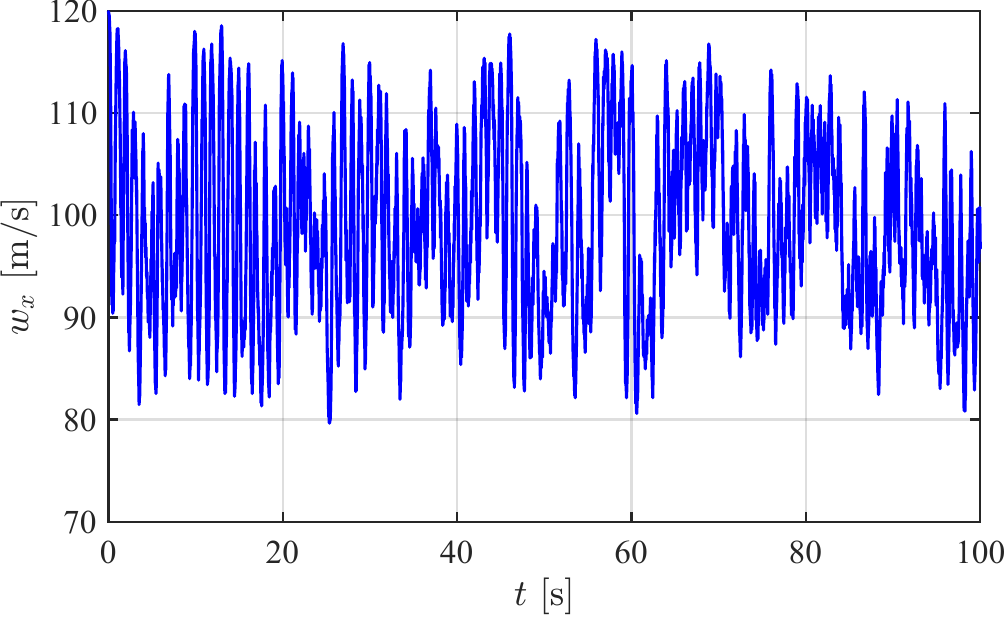}
	\caption{Stochastic zonal wind applied in the case study.}
	\label{fig:sto_w}
\end{figure}

This section \rev{applies} the stochastic wind model~\cite{wind_model}, described in Sec.~\ref{subsec:wind_model}, \rev{as a case study}. The system starts at the design equilibrium altitude $h_0 = h_\text{eq} = 52000$~m, with tether length $l_t = 10000$~m, \rev{$n = 10$} tether masses, and the gondola modeled as a $1$~m cube. Over the $100$~s simulation, a stochastic zonal wind of intensity comparable to the Venusian winds is applied, shown in Fig.~\ref{fig:sto_w}. The wind's dependence on altitude is not modeled in this case, so the whole chain sees the same wind direction and intensity.

\begin{figure}[t]
	\centering
	\includegraphics[width=8cm]{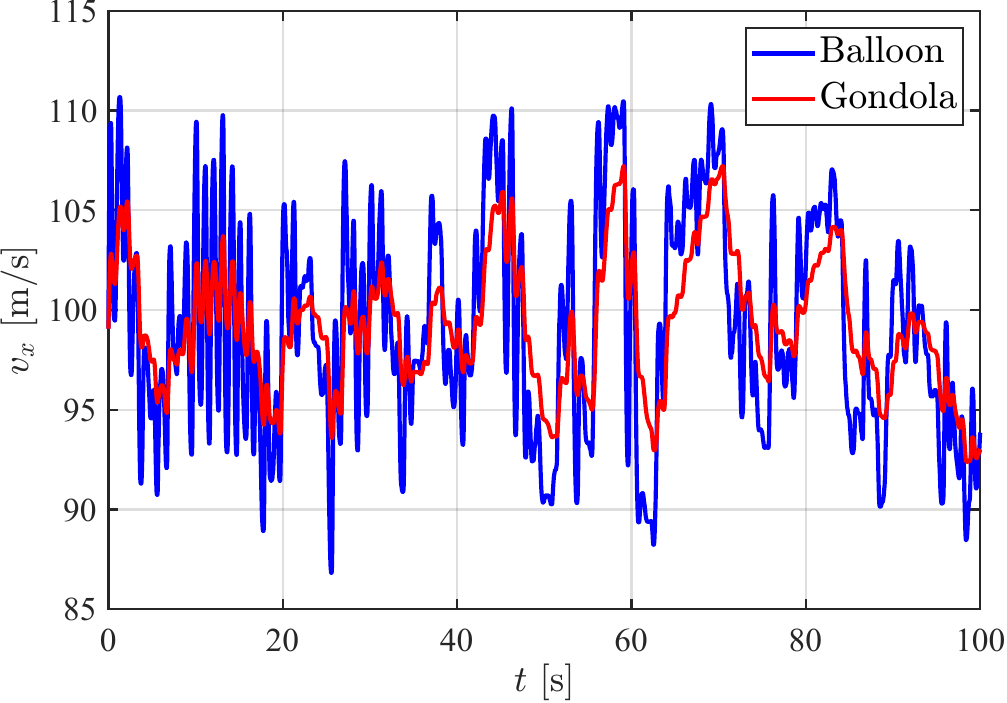}
	\caption{Balloon and gondola velocity in the inertial $x$ direction under the stochastic zonal wind ($n=10$ tether masses).}
	\label{fig:sto_vx}
\end{figure}

The velocity response is shown in Fig.~\ref{fig:sto_vx}. The system is propelled along the inertial $x$ direction by the wind, and the balloon and gondola advance at different speeds. \rev{With its larger area exposed to the flow, the balloon closely follows the gusts, whereas the gondola responds more slowly and with smaller fluctuations, filtered by its inertia and the tether. These results show the framework propagating a prescribed stochastic wind through the full flight chain.}

\rev{Having exercised the framework across these case studies, the next section validates it against experimental and numerical references and examines its sensitivity to the main parameters.}
\section{Validation and Sensitivity Analyses}\label{sec:Validation}
Validation and sensitivity studies are essential to ensure the accuracy and robustness of simulation results. Validation confirms that the simulation framework is capable of reproducing the real system’s behavior by comparing its outputs with analytical, experimental, or reference data. Sensitivity studies evaluate how variations in key parameters affect system performance, highlighting the most influential factors and guiding model refinement. Together, they increase confidence in the framework predictive capability and its suitability for design and mission analysis. \rev{The framework is validated first against an experimental balloon test, then against an independent numerical solver, and finally against an analytical static towing model, followed by a discussion of the modeling assumptions and their limitations.}

\subsection{Experimental Validation: Mojave Multi-Tether Test}\label{subsec:experimental_validation}
\begin{figure}[htbp]
    \centering
    \begin{subfigure}[b]{0.48\textwidth}
        \centering
        \includegraphics[width=\textwidth]{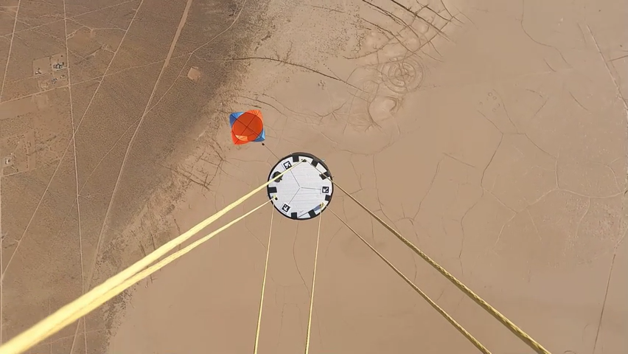}
        \caption{Before the gust}
        \label{fig:mojave_notorsion}
    \end{subfigure}\hfill
    \begin{subfigure}[b]{0.48\textwidth}
        \centering
        \includegraphics[width=\textwidth]{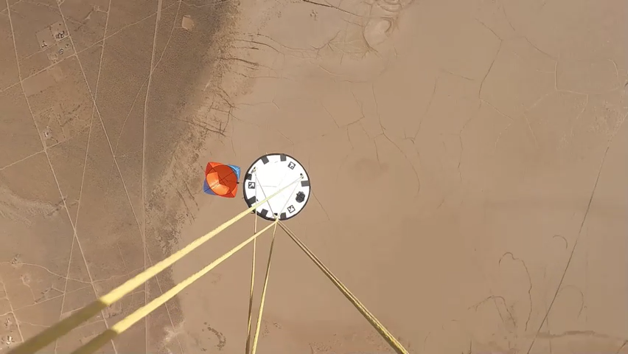}
        \caption{After the pendulum--torsion coupling}
        \label{fig:mojave_torsion}
    \end{subfigure}
    \caption{Mojave Desert test: two snapshots from a camera mounted on the balloon looking down at the gondola. In (a), before the gust, the tethers hang without torsion; in (b), a lateral gust has set the gondola swinging and the pendulum motion has coupled into a rotation about the vertical that twists the tethers. Figure reproduced with author permission from \cite{Quadrelli2024_IPPW}.}
    \label{fig:Multi_tether_Mojave}
\end{figure}

The multi-tether capability is primarily developed to analyze and interpret the balloon flight experiment conducted in the Mojave Desert by the NASA Jet Propulsion Laboratory. During this test, it was noticed that lateral wind perturbations excited a pendulum motion of the gondola, which subsequently induced a torsional rotation about its vertical axis, as visible in Fig.~\ref{fig:Multi_tether_Mojave}.

\begin{figure}[h]
    \centering
    \includegraphics[width=0.6\linewidth]{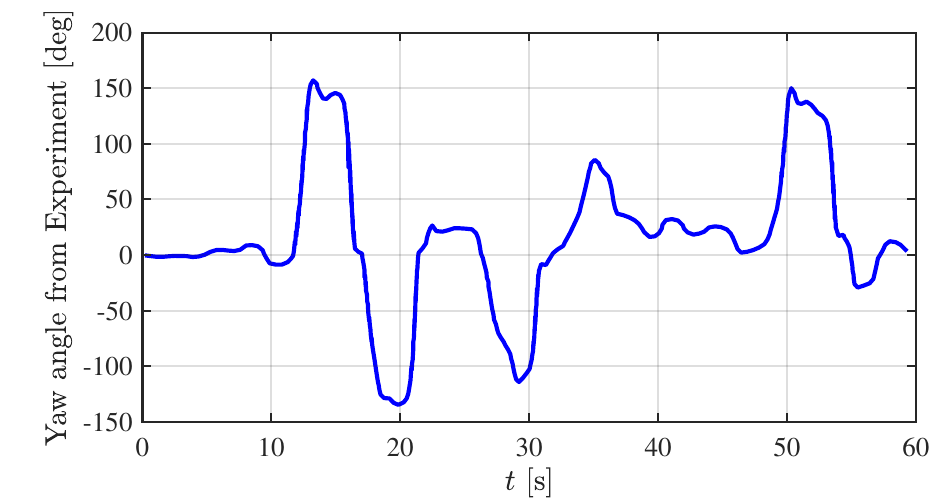}
    \caption{Experimental gondola yaw angle with respect to the balloon extracted from AprilTags.}
    \label{fig:experimental_yaw}
\end{figure}

This torsional response, clearly reflected in the AprilTag-derived yaw measurements shown in Fig.~\ref{fig:experimental_yaw}, is a distinctive signature of the geometric coupling that naturally arises in the tested multi-tether system.

To enable a quantitative comparison between the simulated and experimental torsional response, the gondola yaw angle must be extracted from the simulated attitude. The gondola orientation is represented using a quaternion 
$\mathbf{q} = [q_1 \; q_2 \; q_3 \; q_4]^\top$, 
with $q_4$ denoting the scalar part. The corresponding Direction Cosine Matrix (DCM) mapping vectors from the inertial frame $\{\hat{x}_I,\hat{y}_I,\hat{z}_I\}$ to the body frame $\{\hat{x}_b,\hat{y}_b,\hat{z}_b\}$ is computed as:
\begin{equation}\label{eq:dcm}
\mathbf{C}_{BI}(\mathbf{q})=
\begin{bmatrix}
1-2(q_2^2+q_3^2) & 2(q_1 q_2 + q_3 q_4) & 2(q_1 q_3 - q_2 q_4) \\
2(q_2 q_1 - q_3 q_4) & 1-2(q_1^2+q_3^2) & 2(q_2 q_3 + q_1 q_4) \\
2(q_3 q_1 + q_2 q_4) & 2(q_3 q_2 - q_1 q_4) & 1-2(q_1^2+q_2^2)
\end{bmatrix}.
\end{equation}
Euler angles are then recovered through the $3$--$2$--$1$ intrinsic rotation sequence,
\begin{equation}\label{eq:euler}
\phi = \mathrm{atan2}(C_{23},C_{33}), \qquad
\theta = \arcsin(-C_{13}), \qquad
\psi = \mathrm{atan2}(C_{12},C_{11}),
\end{equation}
corresponding respectively to roll, pitch, and yaw\rev{; the yaw $\psi$ is the quantity compared with the experimental yaw of Fig.~\ref{fig:experimental_yaw}}.

\begin{figure}[htbp]
  \centering
  \begin{subfigure}[b]{0.48\linewidth}
    \centering\includegraphics[width=0.5\linewidth]{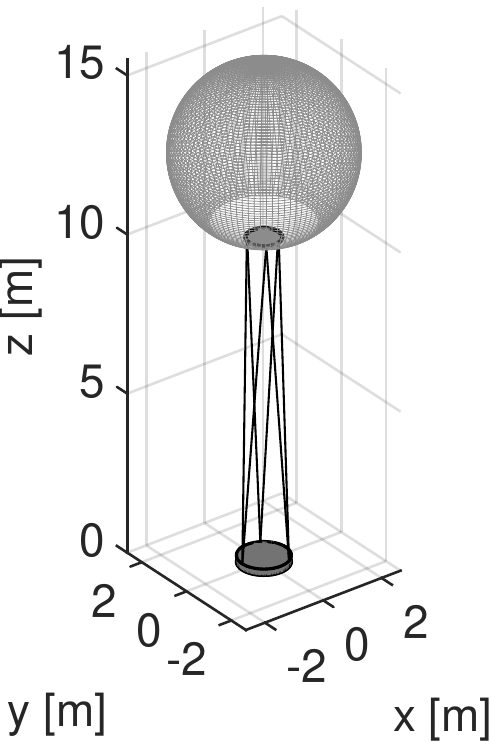}
    \caption{Simulated multi-tether geometry}
    \label{fig:Multi_tether}
  \end{subfigure}\hfill
  \begin{subfigure}[b]{0.48\linewidth}
    \centering\includegraphics[width=0.9\linewidth]{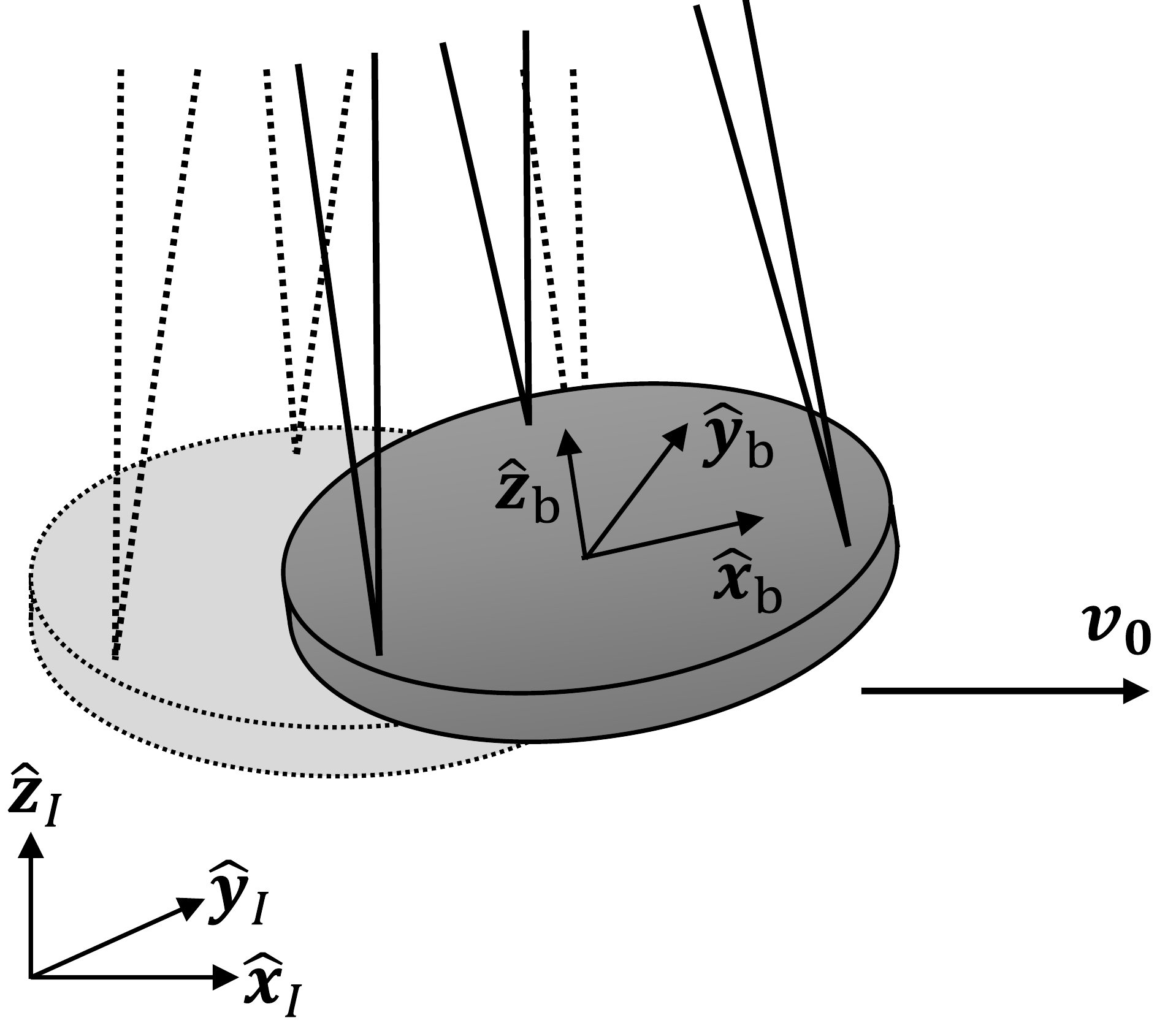}
    \caption{Initial conditions for the simulation}
    \label{fig:gondola_initial_conditions}
  \end{subfigure}
  \caption{Multi-tether simulation setup: geometry and initial conditions.}
  \label{fig:multitether_setup}
\end{figure}

As previously discussed, the native SpaRT framework does not support the simulation of closed-loop tether chains, such as those involving multiple tether attachment points between the balloon and a rigid payload. To overcome this limitation, the present work employs the Lumped-Mass formulation, which offers the flexibility required to model arbitrary multi-tether architectures. To mirror the Mojave configuration, the simulation employs a gondola modeled as a rigid disk of mass $20$~kg and \rev{diameter  $1.5$~m}, suspended at $10$~m distance from the balloon through six tethers arranged in three symmetric attachment nodes (Fig.~\ref{fig:Multi_tether}). Each tether is represented using four lumped masses ($n = 4$). \rev{This resolution is sufficient because the discretization preserves the total axial tether stiffness for any number of elements: the per-element stiffness scales as $k_e = k\,(n+1)$, so the series value is independent of $n$, and the gondola inertia is dominated by the disk. The dominant torsional frequency is therefore set by the geometry and inertia rather than by the number of elements.} Importantly, no initial torsional disturbance is prescribed and no wind is considered. Instead, the gondola is given a small horizontal velocity component ($v_x = 0.5$~m/s, $v_y = 0$) as shown in Fig.~\ref{fig:gondola_initial_conditions}, resulting in a pure lateral swing. Any torsional response, therefore, arises solely from the multi-tether geometry.

\begin{figure}[h]
    \centering
    \includegraphics[width=0.55\textwidth]{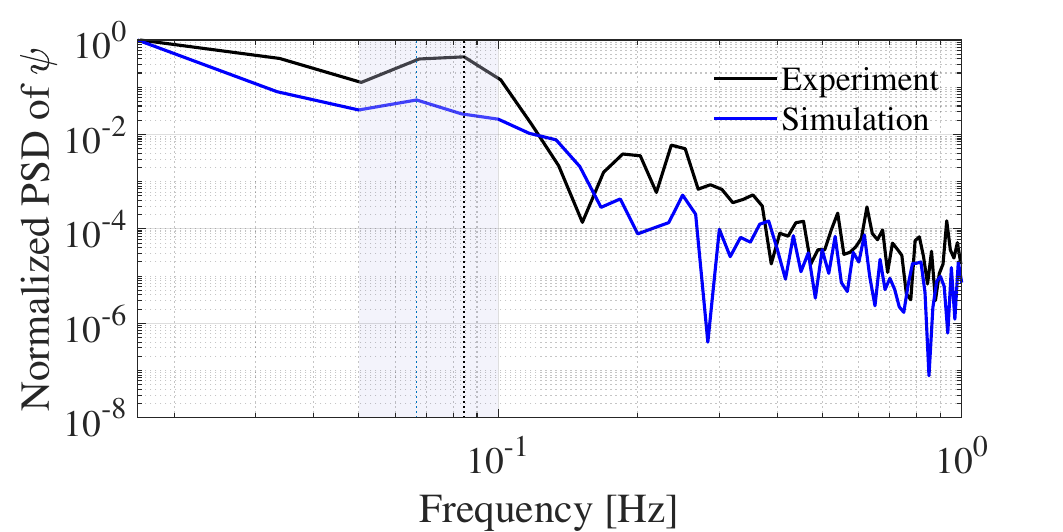}
    \caption{Frequency comparison between simulation and experimental analysis.}
    \label{fig:gondola_freq}
\end{figure}
    
The frequency plot in Fig.~\ref{fig:gondola_freq} demonstrates that a nonzero yaw angle $\psi$ develops as a consequence of the initial swing excitation in the simulated results. This confirms that the geometric asymmetry of the multi-tether system generates unequal axial forces during the pendulum motion, which produce a net torsional moment on the gondola. \rev{This geometric coupling, in which combined translation and rotation of a load on widely spaced cables produces uneven cable stretch and tension, is documented for multi-cable spreader suspensions in container cranes~\cite{Morrish1996}.} The same mechanism is observed in the Mojave test, where wind-induced lateral motion leads to a measurable torsional rotation. The ability of the simulation framework to spontaneously reproduce this pendulum–torsion coupling, without requiring any externally imposed yaw input, constitutes a key qualitative validation of the framework. A first quantitative assessment is obtained by comparing the dominant torsional frequencies. Using Welch spectral estimation on the AprilTag-derived yaw data, the Mojave experiment exhibits a principal torsional mode in the same frequency band (0.05–0.10~Hz) as the simulated gondola response, as shown in  Fig.~\ref{fig:gondola_freq} and Table~\ref{tab:sim_exp_freq_comparison}. In addition to the dominant mode, secondary frequency components appear in a comparable range in both the experiment and the simulation, further reinforcing the consistency between the two responses.
\begin{table}[hbt!]
\caption{\label{tab:sim_exp_freq_comparison} Dominant torsional frequency comparison between Mojave experimental data and the simulated multi-tether configuration.}
\centering
\begin{tabular}{lcc}
\hline
 & Dominant frequency [Hz]  \\ \hline
\textbf{Experiment (Mojave test)} & 0.085 \\
\textbf{Simulation (proposed framework)}   & 0.067  \\ \hline
\end{tabular}
\end{table}
These values lie in the same frequency band despite uncertainties in tether stiffness, damping, and the effective moment of inertia of the gondola. This match, combined with the correct reproduction of the torsional onset mechanism, provides preliminary experimental support for the fidelity of the proposed multi-tether modeling approach. A more detailed quantitative comparison with high-resolution experimental reconstruction will be addressed in future work. Overall, the agreement in both the torsional onset mechanism and its characteristic frequency range provides strong evidence that the proposed multi-tether model captures the essential physics observed in real balloon–gondola systems. Thus, the proposed simulation framework can be used to assess more complex architectures capable of hosting low-altitude instrument packages (e.g., magnetometers, microphones, or cameras) connected through single or multiple tethers.

\subsection{Numerical Validation and Sensitivity Studies}
\begin{figure}[t]
	\centering
	\includegraphics[width=4.0cm]{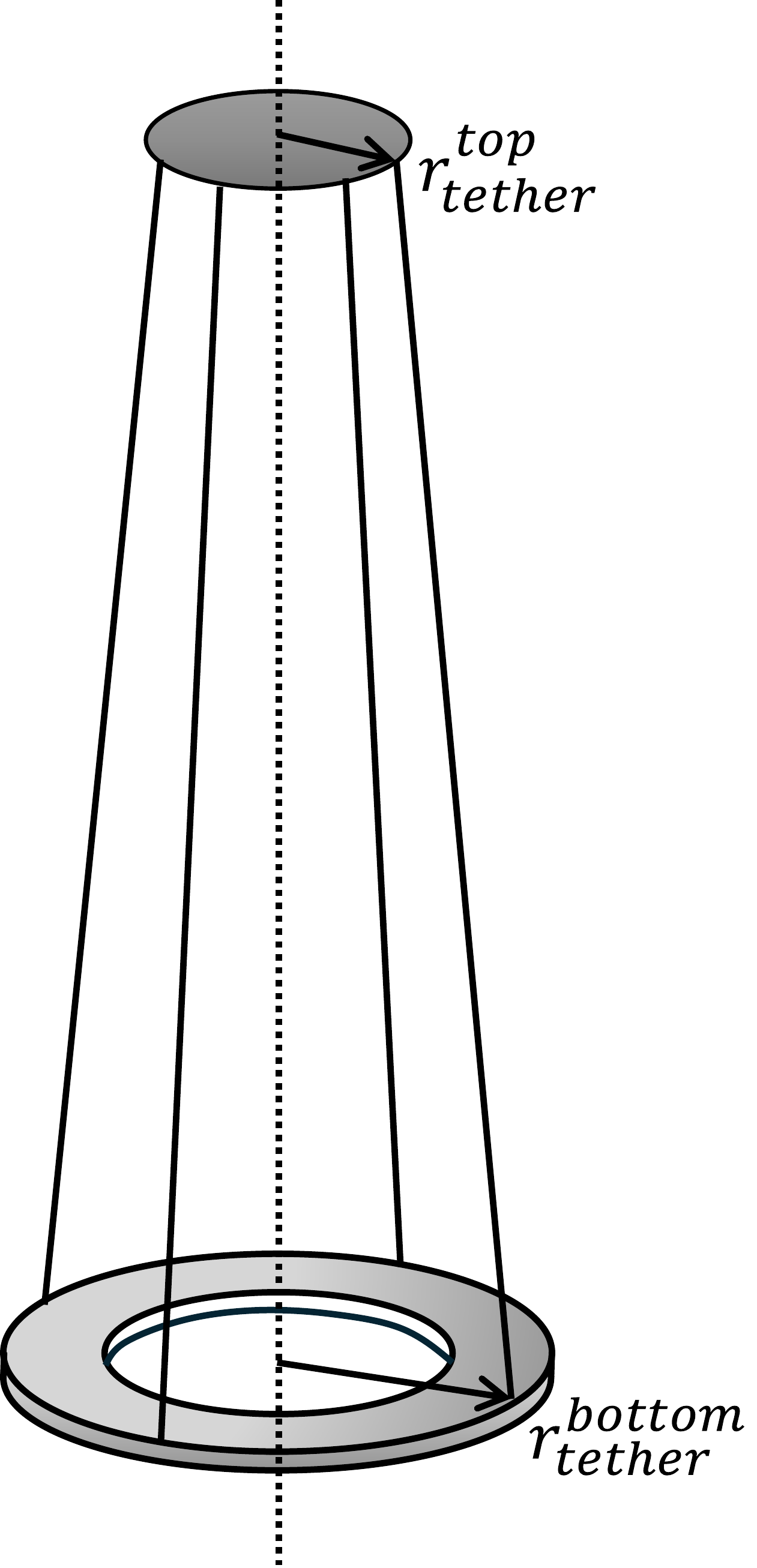}
	\caption{System considered for the sensitivity analyses.}
	\label{fig:sensitivity_study_architecture}
\end{figure}

In this section, we describe two sensitivity studies conducted with the proposed simulation framework and compare the results with those obtained with a validated and open-source Multi-physics Dynamics Simulation Engine called \textit{Project Chrono} \cite{PyChrono}. In this study, the tether length is varied to understand if the response makes physical sense. The architecture considered is depicted in Fig.~\ref{fig:sensitivity_study_architecture}. \rev{The torsional response is a property of the multi-tether geometry, since a single tether carries none. The two studies isolate the quantities that set it: the tether length, which fixes how fast a torsional disturbance travels along the cable and therefore the period and amplitude, and the body inertia together with the attachment radius, which set the stiffness and inertia of the effective torsional oscillator and therefore its natural frequency. This mode matters for a gondola carrying instruments whose pointing is sensitive to it, and the framework predicts where it lies.} 

\subsubsection{Tether Length Study}
\begin{figure}[t]
  \centering
  \begin{subfigure}[b]{0.49\linewidth}
    \centering\includegraphics[width=\linewidth]{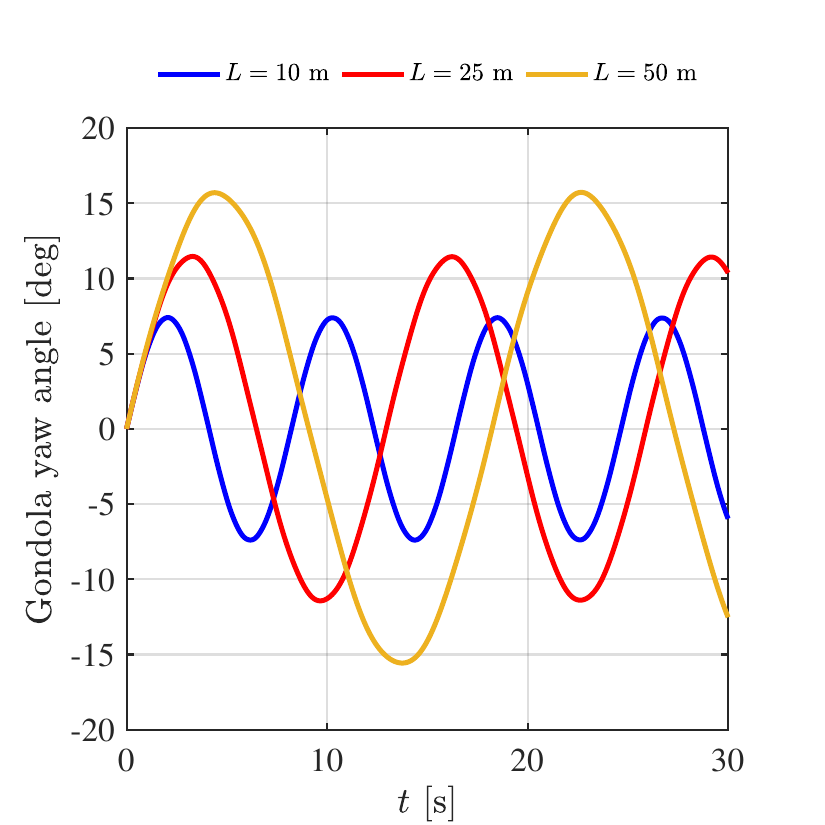}
    \caption{Proposed framework}
    \label{fig:sens_analysis_tether_length_time}
  \end{subfigure}\hfill
  \begin{subfigure}[b]{0.49\linewidth}
    \centering\includegraphics[width=\linewidth]{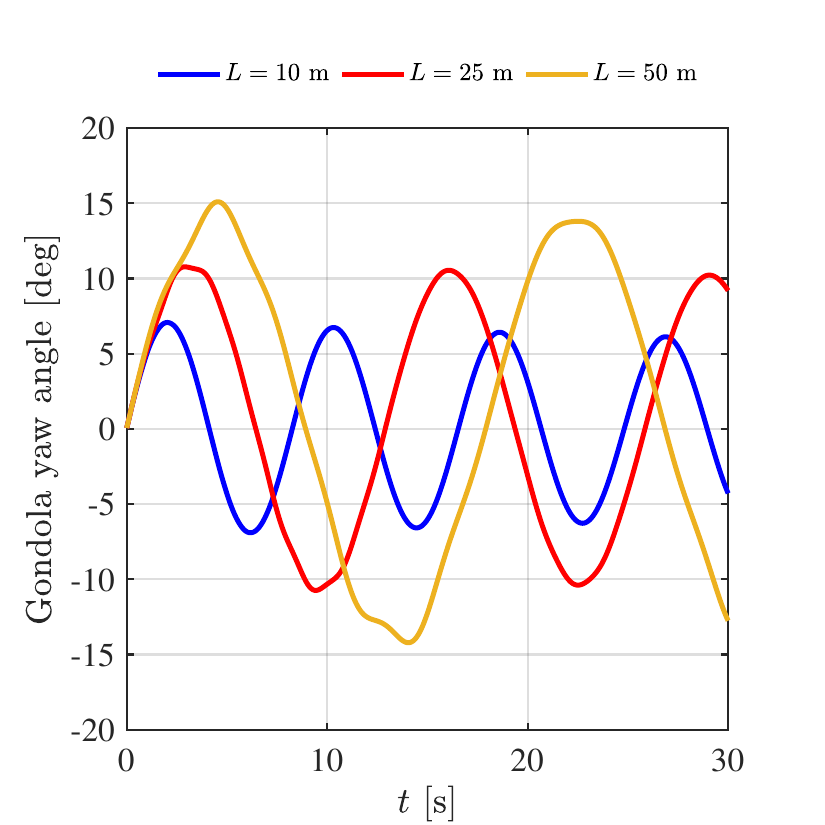}
    \caption{Project Chrono}
    \label{fig:sens_analysis_tether_length_time_chrono}
  \end{subfigure}
  \caption{\label{fig:sens_analysis_tether_length} Tether length sensitivity, yaw time response: proposed framework and Project Chrono; $L$ is the vertical distance between the tether attachment planes at rest.}
\end{figure}

This study varies the tether length with the balloon fixed, so the upper disk does not rotate. The tether length is set by the vertical distance between the attachment planes at rest, the tethers being inclined. The parameters are $m_{body}=20$~kg for the hanging body; $r^{\text{top}}_{\text{tether}}=1$~m and $r^{\text{bottom}}_{\text{tether}}=2$~m for the radii of the tether attachment circles on the balloon and on the hanging body; and $r_{ext}=2.1$~m, $r_{int}=1.3$~m, $h=0.2$~m for the external radius, internal radius, and thickness of the hollow cylinder. No wind is applied, and an initial angular velocity $\omega_0=0.1$~rad/s about the z-axis excites the response, analyzed through the yaw angle. Figure~\ref{fig:sens_analysis_tether_length_time} shows the yaw as the tether length varies: a longer tether takes longer to transmit the rotation between its ends, so the oscillation period grows and the frequency decreases, as expected physically, while the amplitude increases. The oscillations remain bounded, consistent with a stable undriven response. 

The same case run in \textit{Project Chrono} agrees with the framework (Fig.~\ref{fig:sens_analysis_tether_length_time_chrono}), the small differences arising from the integrator, with numerical damping visible after some time. Table~\ref{tab:simulator_vs_chrono_freq} shows the dominant frequencies match.

\begin{table}[hbt!]
\caption{\label{tab:simulator_vs_chrono_freq} Dominant torsional frequency comparison between Lumped-Mass and Project Chrono; subscripts denote $L$ in m, the vertical distance between the tether attachment planes at rest.}
\centering
\begin{tabular}{lccc}
\hline
 & $f_{10}$ [Hz] & $f_{25}$ [Hz] & $f_{50}$ [Hz] \\ \hline
\textbf{Lumped-Mass}    & 0.125 & 0.077 & 0.057 \\
\textbf{Project Chrono} & 0.125 & 0.077 & 0.057 \\ \hline
\end{tabular}
\end{table}

\subsubsection{Hanging Body Outer Radius Study}
\begin{figure}[t]
  \centering
  \begin{subfigure}[b]{0.49\linewidth}
    \centering\includegraphics[width=\linewidth]{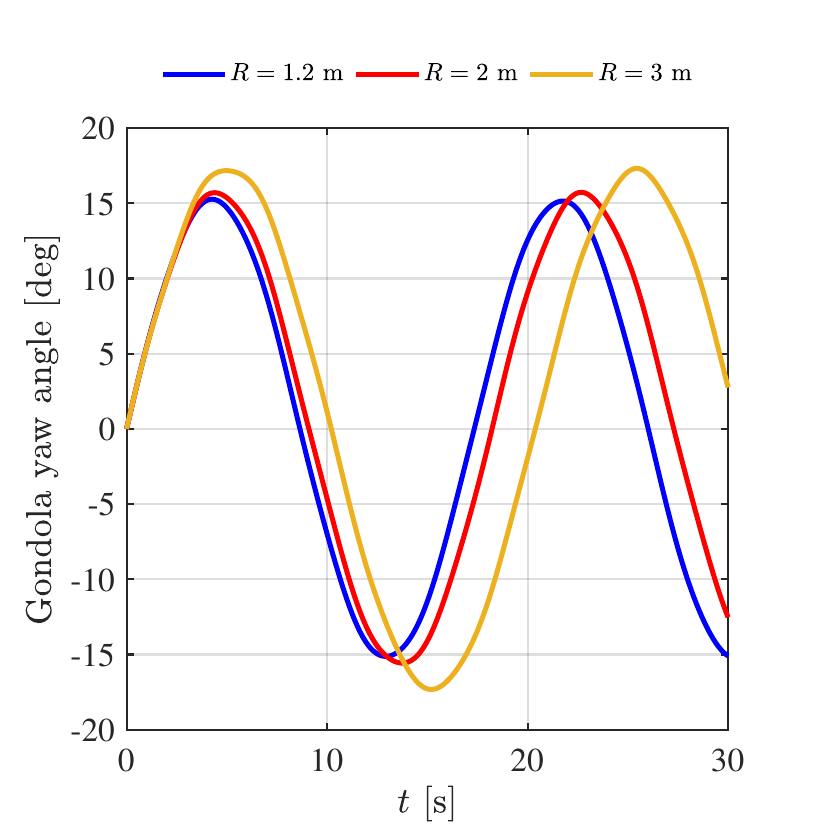}
    \caption{Proposed framework}
    \label{fig:sens_analysis_outer_radius_time}
  \end{subfigure}\hfill
  \begin{subfigure}[b]{0.49\linewidth}
    \centering\includegraphics[width=\linewidth]{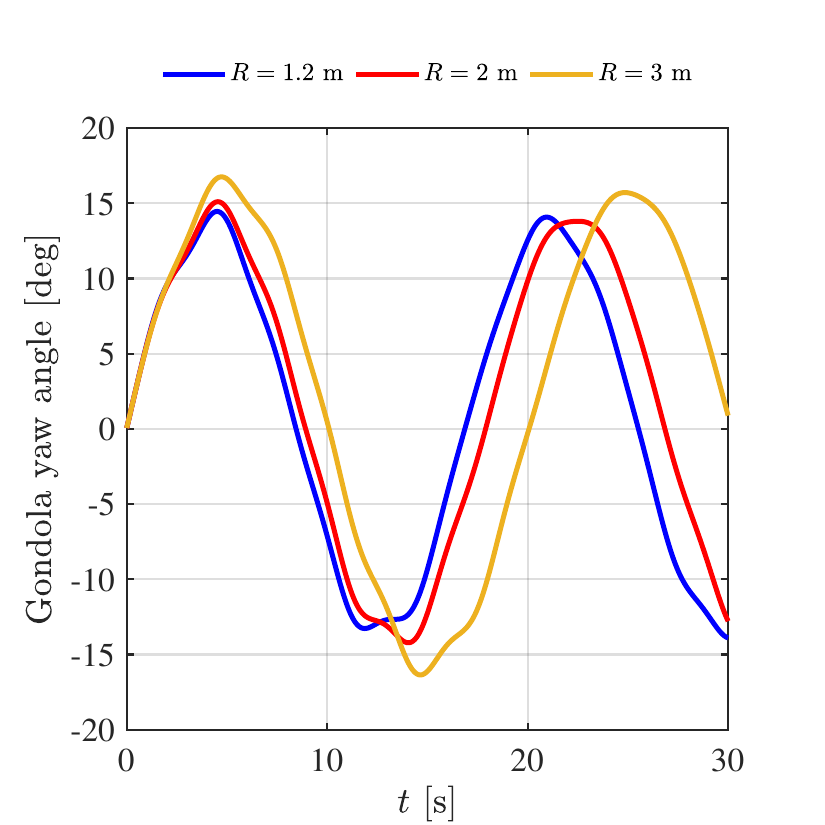}
    \caption{Project Chrono}
    \label{fig:sens_analysis_outer_radius_time_chrono}
  \end{subfigure}
  \caption{Outer-radius sensitivity, yaw time response: proposed framework and Project Chrono.}
  \label{fig:sens_analysis_outer_radius}
\end{figure}

\begin{figure}[h]
	\centering
	\includegraphics[width=2.4cm]{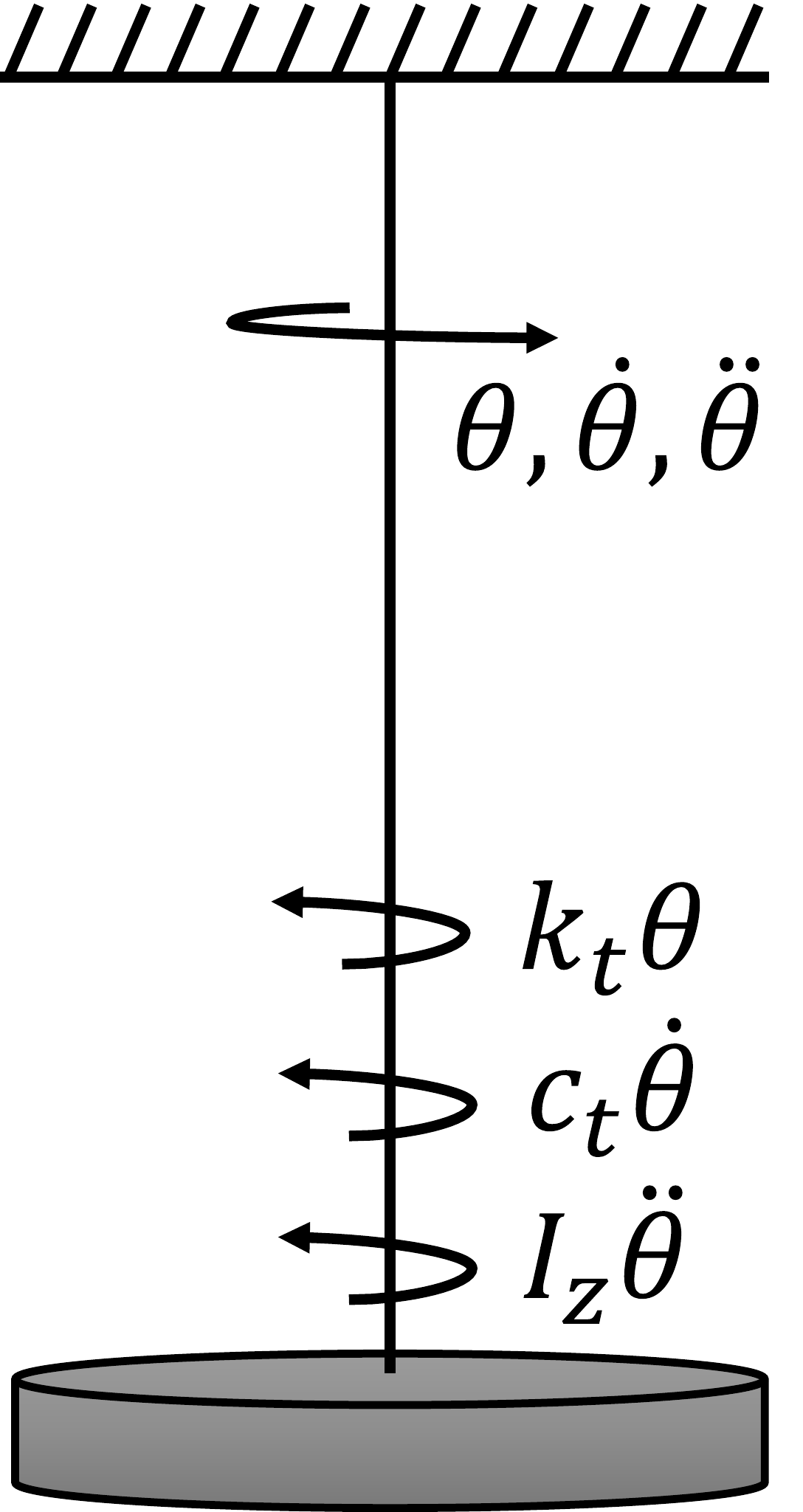}
	\caption{1-degree-of-freedom system to study the torsional dynamic response.}
\label{fig:simple_system_studied_for_torsional_response}
\end{figure}

This study varies the hanging-body outer radius and the tether attachment radius, again with the balloon fixed. The parameters are $m_\textit{body}=20$~kg for the hanging body; $r^{\text{top}}_{\text{tether}}=1$~m for the upper attachment radius; $r^{\text{bottom}}_{\text{tether}}$ and $r_\textit{ext}$ as the two varied quantities; and $r_\textit{int}=1.3$~m, $h=0.2$~m for the internal radius and thickness of the hollow cylinder. No wind is considered for this simulation, and an initial angular velocity $\omega_0=0.1$ rad/s along the z-axis is applied on the hanging body in order to study the response. As in the previous analysis, the yaw angle is used to analyze the system's torsional response. In Fig.~\ref{fig:sens_analysis_outer_radius_time}, the yaw angle is plotted as both the hollow cylinder outer radius and the tether attachment radius vary. The response aligns with expected physical behavior: increasing either radius lengthens the oscillation period. A larger radius increases both the torsional inertia, which lengthens the period, and the torsional stiffness, which shortens it; the inertia effect prevails. \textit{Project Chrono} yields consistent results, as shown in Fig.~\ref{fig:sens_analysis_outer_radius_time_chrono}. \rev{The inertia effect can be explained using a reduced single-degree-of-freedom model, introduced solely to illustrate this trend rather than to represent the true nonlinear, three-dimensional simulated dynamics. This simplified model demonstrates that greater inertia lowers the natural frequency, thereby increasing the period.} The representative system for this example is shown in Fig.~\ref{fig:simple_system_studied_for_torsional_response}.
Considering the absence of external forces, the general homogeneous equation that expresses the torsional system behavior is:
\begin{equation}
I_z \ddot{\theta} + c_t \dot{\theta} + k_t \theta = 0
\end{equation}
This equation can also be written in the following canonical form in the Laplace domain:
\begin{equation}
s^2 + 2 \zeta \omega_n s + \omega_n^2 = 0 ,
\end{equation}
where $\omega_n = \sqrt{\frac{k_t}{I_z}}$ is the natural frequency of this simple system. From this equation, it can be seen that the natural frequency decreases as the body inertia (calculated about the z-axis in this case) increases if the torsional stiffness of the system changes with less importance compared to the inertia. The inertia increases if the mass of the hollow cylinder and its inner radius are kept constant while the outer radius is increased. Also, the torsional stiffness increases as the radius of the tether attachment points increases because, for the same yaw angle generated, the cable displacement will be higher if the distance between the tether attachment point and the center of mass of the body increases. Stiffness also increases because the moment arm of the tether forces generating the torsional response increases if the distance of the tether attachment points on the body increases. It is essential to notice that the single cable itself does not show a torsional response. The system as a whole shows a torsional response as a composition of three-dimensional effects due to the tension exerted from each cable. \rev{The oscillations remain bounded, consistent with a stable undriven response.} Finally, the responses in Fig.~\ref{fig:sens_analysis_outer_radius_time} and Fig.~\ref{fig:sens_analysis_outer_radius_time_chrono} show slightly different results, and the additional oscillations are caused by the integration method used in \textit{Project Chrono}. 

\subsection{Kilometer-scale Tether Validation}
\begin{figure}[htbp]
	\centering
	\includegraphics[width=8.2cm]{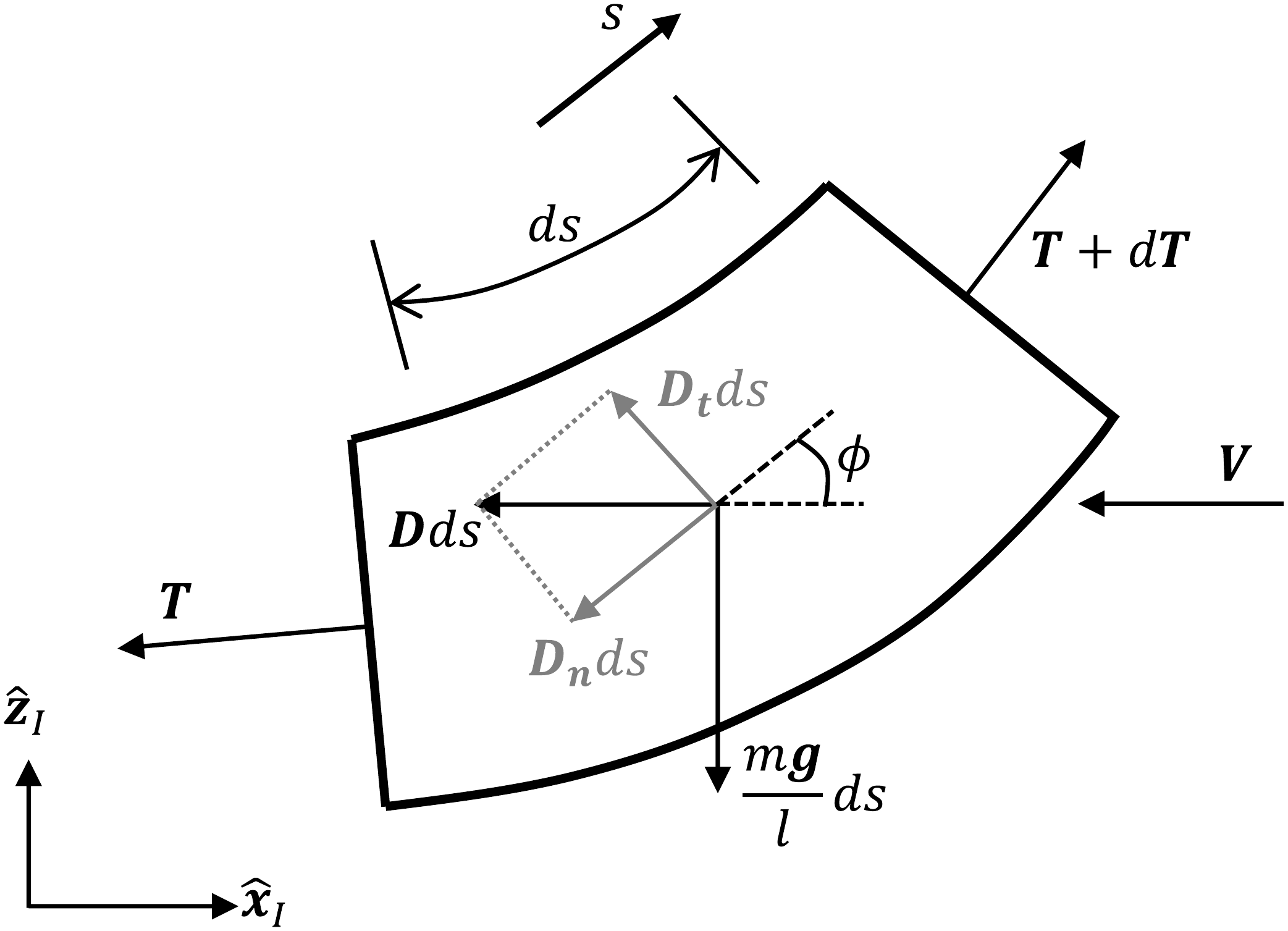}
	\caption{Cable infinitesimal element \cite{Marine_vehicles}.}
	\label{fig:static_infinitesimal_element}
\end{figure}

To evaluate a tethered towed body instrument for sub-cloud sensing, NASA's Jet Propulsion Laboratory has carried out studies using a static model \cite{Marine_vehicles} for towing analysis, so comparisons with results obtained using the static model are made to validate the proposed simulation framework. 
The reference document \cite{IIPW} presents several tests with different configurations. However, for this comparison study, only the configuration selected as the design configuration in the document is considered. The towed body mass is $m_\text{body}=4$ kg, while the shape considered for the aerodynamic forces is a sphere with the following parameters: $C_d = 0.47$ for the drag coefficient, $d = 0.1$ m for the sphere diameter. The static modeling approach assumes cable inextensibility, and it employs a curvilinear axial coordinate $s$, which is zero at the bottom end of the cable with a positive direction upwards along the cable. The free-body diagram is shown in Fig.~\ref{fig:static_infinitesimal_element}, where the drag components are expressed per unit length. 
The predominant external forces acting on the system are fluid drag, with tangential drag regulated by a frictional drag coefficient \( C_t \), and normal drag scaling with a crossflow drag coefficient \( C_n \). The equations governing \( T \) and \( \phi \) can be integrated along the cable coordinate \( s \) to determine the static configuration of the cable. Two boundary conditions are required, typically obtained from a force balance acting on the vehicle. This balance, primarily influenced by drag, weight, and cable tension, provides values for both \( T(0) \) and \( \phi(0) \). The ODE system will finally be:
\begin{equation}
\label{eq:static}
\begin{cases}
\frac{d\phi}{ds}&=\frac{\frac{mg}{l} \cos{\phi} -\frac{1}{2} \rho(z) C_n d_t V^2 \sin^2{\phi}}{T} \\
\frac{dT}{ds}&=\frac{mg}{l} \sin{\phi} +\frac{1}{2} \rho(z) C_t d_t V^2 \cos^2{\phi} \\
\frac{dx}{ds}&=\cos{\phi} \\
\frac{dz}{ds}&=\sin{\phi}
\end{cases}
\end{equation}

\begin{figure}[htbp]
	\centering
	\includegraphics[width=11.5cm]{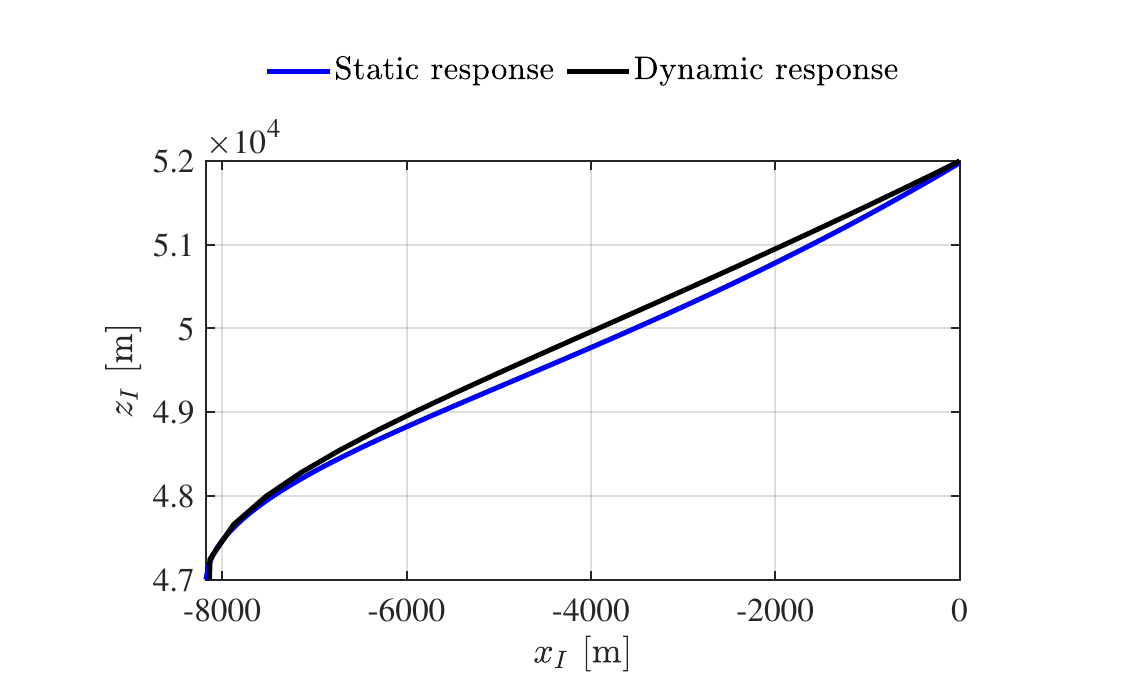}
	\caption{Static versus dynamic analysis for towed body.}
	\label{fig:StaticVsDynamic}
\end{figure}

For the tether, the following parameters are considered: $d_t = 0.5\times10^{-3}$~m for the tether diameter (distinct from the probe sphere diameter $d = 0.1$~m), $l=9.73$ km for the tether length, $m=2.3$ kg for the tether mass, $C_n=1$ for the normal aerodynamic drag coefficient, $C_t=0.03$ for the tangential aerodynamic drag coefficient. For the comparison, the initial conditions used for the static analysis are: $\phi_0 = 87.2727 ^\circ$, $T_0 = \sqrt{F_g^2+F_a^2}$ N, where $F_g$ is the gravity force and $F_a$ is the aerodynamic force acting on the towed body at $s=0$ m, $x_0=0$ m, $z_0=47$ km. For the dynamic simulation using the Lumped-Mass approach, it is necessary to fix the balloon and consider the wind shear acting on the system, not the absolute wind. \rev{In the towed-body concept the tether length is governed by the wind shear, since a larger shear between the two ends of the tether supports a longer tether. For the present point design the probe hangs at 47~km below a balloon at 52~km on a 9.73~km tether; over this altitude range the zonal wind rises from about 73~m/s to about 84~m/s, a shear of roughly 2~m/s per kilometer.} The comparison is reported in Fig.~\ref{fig:StaticVsDynamic}. 

The differences in the responses arise from the distinct approaches used. The proposed simulation framework is more precise, as it accounts for distributed inertia, elasticity, and aerodynamic loads along the 9.73 km tether. This satisfactory result demonstrates that the proposed framework is also capable of simulating kilometer-scale tether configurations.

\subsection{Assumptions and Limitations}\label{subsec:assumptions_limitations}
\rev{The framework rests on modeling assumptions stated in context in Secs. \ref{sec:Aerodm} to \ref{sec:Validation} and collected here with their effect on the results. The balloon, gondola, and towed bodies are treated as rigid, the balloon as fully inflated and spherical, and temperature effects on the dynamics are neglected; the atmosphere is taken as pure CO$_2$ for the viscosity, with density and viscosity from the Venus Climate Database and the latitude fixed at 45 degrees. The tether is described either by the elastic Lumped-Mass model, whose damping coefficient is a representative value rather than one derived from material properties, or by the rigid DeNOC links, which omit elasticity and are limited to tree topologies, so the closed chain multi-tether cases use the Lumped-Mass model. Five points bear most on the validity of the conclusions. First, the multi-tether and kilometer-scale validations hold the balloon fixed, which isolates the gondola torsion and the static cable shape from the much slower balloon motion and matches the fixed top of the static reference; these cases therefore do not exercise the coupling between the balloon and the tether, which the free flight cases of Secs.~\ref{subsec:approachescomp} and \ref{sec:stochastic} do. Second, the wind is deterministic in all analyses except the case study of Sec.~\ref{sec:stochastic}, which applies a precomputed zonal realization obtained from the stochastic wind model described in Sec.~\ref{subsec:wind_model}. Since Venus wind data at the gust scales relevant to the aerobot are not available, the stochastic model is validated against terrestrial data and provides a preliminary gust-response capability, suitable for evaluating response trends rather than quantitative Venusian gust statistics. Third, the sail model neglects the roll rotation, a second order effect, and the downwash distance dependence, and assumes symmetric profiles and a linear lift coefficient; these affect the control effort and the residual tracking error, not the demonstrated feasibility of lateral control. Fourth, for all bodies except the sail only drag is modeled, applied at the center of mass taken to coincide with the center of pressure, with a sphere drag correlation dependent on the Reynolds number for the balloon; this affects the fine attitude rather than the gross trajectory. Fifth, the drone is coupled in one direction, the tether and gondola states driving the MAV model without feedback to the towed system, and docking is not modeled; this holds while the drone does not perturb the gondola, which is the tracking regime studied, and a coupled docking phase is left to future work.}
\section{Conclusions} \label{sec:conclusions}
\rev{This paper describes a physics-based flight-mechanics simulation framework for the dynamic modeling and performance evaluation of future Venus aerobot systems at the Jet Propulsion Laboratory. The framework captures the full flight-chain dynamics of variable-topology configurations, including the inflated balloon envelope, single- and multi-tether suspensions, several gondola types, towed instrumentation and stabilizer elements, and attaching/re-attaching drones, and thereby serves as a design-and-analysis tool for future Venus exploration missions that employ aerobot platforms. It enables comparative, system-level assessments of aerobot behavior in uncertain Venusian atmospheric environments, spanning configurations from short-tethered payloads to multi-kilometer towed bodies. Its modular structure allows new components and mission scenarios to be incorporated with minimal changes to the existing model, supporting both the incremental studies reported here and future extensions.}
As part of this development, two complementary tether dynamics modeling approaches are implemented and are described in the paper: the Lumped-Mass method and the recursive Decoupled Natural Orthogonal Complement (DeNOC) formulation.
The comparative analysis of the DeNOC and Lumped-Mass modeling approaches \rev{showed close agreement in the system trajectories while revealing a marked difference in computational cost.} Numerical studies included successful correlation with flight test data and indicated that the DeNOC approach offers improved computational efficiency without compromising accuracy in simulated studies. \rev{Specifically, the DeNOC formulation reduced the per-integration-step computational complexity from $O(n^3)$ for the Lumped-Mass model to $O(n)$ in the number of tether elements $n$, and its cost was found to be independent of tether length, whereas the Lumped-Mass cost increased as the tether was shortened. These results support the use of the DeNOC robotics-based approach for modeling tethered systems, viewed as examples of continuum manipulation systems.}
Aerodynamic effects are modeled for all components, and a stochastic wind environment was included to represent Venusian atmospheric variability at spatial scales comparable with the aerobot scale. Additional contributions included \rev{a preliminary demonstration of trajectory-control feasibility} using actuated aerodynamic surfaces on towed bodies and the feasibility of in-flight rendezvous between the gondola and attaching/re-attaching drones used to sample the atmosphere. \rev{The demonstrated feasibility of altering the balloon's trajectory with a tethered sail provides a passive lateral-control option for the aerobot and motivates further study of closed-loop guidance.}
The framework and its numerical results have been validated against subscale flight data acquired in the \rev{Mojave Desert}, supported by studies and reference materials, and have reinforced the reliability of the proposed Venus aerobot simulation framework. \rev{In particular, the framework reproduced the pendulum--torsion coupling observed in the Mojave test, yielding a simulated dominant torsional frequency of $0.067$~Hz against the measured $0.085$~Hz, both values falling in the same $0.05$--$0.10$~Hz band.} Initial validation studies using the open-source multi-physics simulation engine \textit{Project Chrono} have produced promising results, detailed in this research. \rev{The dominant torsional frequencies obtained with the two approaches are in close agreement across the three tether-length cases, with the small residual differences attributable to the numerical integrator, and the kilometer-scale towing configuration was validated against a static cable model for a $9.73$~km tether.} Sensitivity analyses are conducted to delineate the \rev{framework's} limitations and ensure the accuracy of the results through comparison with simple models and physical principles.

\section*{Acknowledgments}
This research was carried out at the Jet Propulsion Laboratory, California Institute of Technology under a contract with the National Aeronautics and Space Administration (80NM0018D0004), as part of the JPL Visiting Student Research Program that hosted Mr. Vergari and Mr. De Matteis under the mentorship and supervision of Dr. Quadrelli and Dr. Rossi at JPL. The authors are grateful to Dr. Kim Aaron for beneficial discussions. \rev{During the preparation of this manuscript, the authors used Claude AI to assist with language editing and to improve the readability of portions of the text. All technical content, analyses, and conclusions were conceived, verified, and approved by the authors, who take full responsibility for the content of the publication.}

\bibliography{references}

@book{taylor2014,
  title={The Scientific Exploration of Venus},
  author={Taylor, F. W.},
  year={2014},
  publisher={Cambridge University Press},
  address = {Cambridge, UK},
  doi = {10.1017/CBO9781139151245}
}

@article{surface_pictures,
author = {Garvin, James and Head, James and Zuber, Maria and Helfenstein, Paul},
year = {1984},
month = {06},
pages = {3381--3399},
title = {Venus: The nature of the surface from Venera panoramas},
volume = {89},
number = {B5},
journal = {Journal of Geophysical Research: Solid Earth},
doi = {10.1029/JB089iB05p03381}
}

@incollection{smrekar1997large,
author = {Smrekar, Suzanne and Kiefer, Walter and Stofan, Ellen},
year = {1997},
month = {02},
pages = {845--878},
title = {Large Volcanic Rises on Venus},
booktitle = {Venus II: Geology, Geophysics, Atmosphere, and Solar Wind Environment},
publisher = {University of Arizona Press},
  editor = {Bougher, S. W. and Hunten, D. M. and Phillips, R. J.},
  address = {Tucson, AZ}
}

@article{veritas_davinci,
author = {Widemann, Thomas and Smrekar, Suzanne E. and Garvin, James B. and Straume-Lindner, Anne Grete and Ocampo, Adriana C. and Schulte, Mitchell D. and Voirin, Thomas and Hensley, Scott and Dyar, M. Darby and Whitten, Jennifer L. and Nunes, Daniel C. and Getty, Stephanie A. and Arney, Giada N. and Johnson, Natasha M. and Kohler, Erika and Spohn, Tilman and O'Rourke, Joseph G. and Wilson, Colin F. and Way, Michael J. and Ostberg, Colby and Westall, Frances and H{\"o}ning, Dennis and Jacobson, Seth and Salvador, Arnaud and Avice, Guillaume and Breuer, Doris and Carter, Lynn and Gilmore, Martha S. and Ghail, Richard and Helbert, J{\"o}rn and Byrne, Paul and Santos, Alison R. and Herrick, Robert R. and Izenberg, Noam and Marcq, Emmanuel and Rolf, Tobias and Weller, Matt and Gillmann, Cedric and Korablev, Oleg and Zelenyi, Lev and Zasova, Ludmila and Gorinov, Dmitry and Seth, Gaurav and Rao, C. V. Narasimha and Desai, Nilesh},
year = {2023},
month = {10},
title = {Venus Evolution Through Time: Key Science Questions, Selected Mission Concepts and Future Investigations},
volume = {219},
journal = {Space Science Reviews},
doi = {10.1007/s11214-023-00992-w},
  number = {7},
  eid = {Paper 56}
}

@misc{envision2021,
      title={{EnVision}: understanding why our most {Earth}-like neighbour is so different},
      author={Richard Ghail and Colin Wilson and Thomas Widemann and Lorenzo Bruzzone and Caroline Dumoulin and Jörn Helbert and Robbie Herrick and Emmanuel Marcq and Philippa Mason and Pascal Rosenblatt and Ann Carine Vandaele and Louis-Jerome Burtz},
      howpublished={arXiv preprint},
      year={2017},
      eprint={1703.09010},
      archivePrefix={arXiv},
      primaryClass={astro-ph.EP},
      url={https://arxiv.org/abs/1703.09010},
}

@article{VEGA,
title = {The VEGA Venus balloon experiment},
journal = {Advances in Space Research},
volume = {7},
number = {12},
pages = {295-298},
year = {1987},
issn = {0273-1177},
doi = {10.1016/0273-1177(87)90233-X},
author = {J.E. Blamont}
}

@inproceedings{jpl_venus_aerobot,
author = {Cutts, James and Kerzhanovich, Viktor and Balaram, J. and Campbell, Bruce and Gershman, Robert and Greeley, Ronald and Hall, Jeffery and Cameron, Jonathan and Klaasen, Kenneth and Hansen, David},
year = {1999},
title = {Venus Aerobot Multisonde Mission},
booktitle = {International Balloon Technology Conference, AIAA Paper 1999-3857},
doi = {10.2514/6.1999-3857},
  address = {Norfolk, VA}
}

@inproceedings{Balloon,
author = {Jeffery L. Hall and Jonathan Cameron and Michael Pauken and Jacob Izraelevitz and Mitchell W. Dominguez and Kristopher T. Wehage},
title = {Altitude-Controlled Light Gas Balloons for Venus and Titan Exploration},
booktitle = {AIAA Aviation 2019 Forum, AIAA Paper 2019-3194},
year = {2019},
doi = {10.2514/6.2019-3194},
  address = {Dallas, TX}
}

@article{PH,
author = {Valentina {Lo Gatto} and Jacob S. Izraelevitz and Michael T. Pauken and Ashish Goel and Rebekah Lam and Jeffery L. Hall},
title = {Inflation sequence tradeoffs and laboratory demonstration of a prototype variable-altitude {Venus} aerobot},
journal = {Acta Astronautica},
volume = {214},
pages = {757--773},
year = {2024},
doi = {10.1016/j.actaastro.2023.11.035}
}

@inproceedings{VenusAerobot,
author = {Jeffery L. Hall and Michael Pauken and Aaron Schutte and Siddharth Krishnamoorthy and Carolina Aiazzi and Jacob Izraelevitz and Tim Lachenmeier and Caleb Turner},
title = {Prototype Development of a Variable Altitude Venus Aerobot},
booktitle = {AIAA Aviation 2021 Forum, AIAA Paper 2021-2696},
year = {2021},
doi = {10.2514/6.2021-2696},
  address = {Virtual Event}
}

@inproceedings{Izraelevitz2022,
author = {Jacob Izraelevitz and Michael Pauken and Siddharth Krishnamoorthy and Ashish Goel and Carolina Aiazzi and Leonard Dorsky and James Cutts and Jeffery L. Hall and Caleb Turner and Tim Lachenmeier},
title = {Subscale Prototype and Hangar Test Flight of a Venus Variable-Altitude Aerobot},
booktitle = {2022 IEEE Aerospace Conference (AERO)},
year = {2022},
doi = {10.1109/AERO53065.2022.9843453},
  address = {Big Sky, MT},
  pages = {1--11}
}

@article{Izraelevitz2025,
author = {Jacob S. Izraelevitz and Siddharth Krishnamoorthy and Ashish Goel and Carolina Aiazzi and Michael Pauken and Gerald Walsh and Carl Leake and Christopher Lim and Abhinandan Jain and  Leonard Dorsky and Kevin H. Baines and James A. Cutts and Jeffery L. Hall and Caleb Turner and Carlos Quintana and Kevin Carlson and Tim Lachenmeier and Paul K. Byrne},
title = {Flight Demonstration and Model Validation of a Prototype Variable-Altitude Venus Aerobot},
journal = {Journal of Aircraft},
year = {2026},
doi = {10.2514/1.C038314},
  volume = {63},
  number = {1},
  pages = {344--362}
}

@techreport{VFM,
  author = {Martha S. Gilmore and Patricia M. Beauchamp and Richard Lynch and Michael J. Amato},
  title = {Venus Flagship Mission Decadal Study Final Report},
  institution = {NASA},
  year = {2020},
  month = {August}
}

@book{Quaternions,
  author = {Wie, B.},
  title = {Space Vehicle Guidance, Control and Astrodynamics},
  publisher = {AIAA},
  year = {2015},
  doi = {10.2514/4.102752},
  series = {AIAA Education Series},
  address = {Reston, VA}
}

@article{Tether_dynamics,
  author = {Linskens, H. T. K. and Mooij, E.},
title = {Tether Dynamics Analysis and Guidance and Control Design for Active Space-Debris Removal},
journal = {Journal of Guidance, Control, and Dynamics},
volume = {39},
number = {6},
pages = {1232-1243},
year = {2016},
doi = {10.2514/1.G001651}
}

@inproceedings{Tether_aerodynamics,
author = {Paul Williams and Daniel Sgarioto and Pavel Trivailo},
title = {Motion Planning for an Aerial-Towed Cable System},
booktitle = {AIAA Guidance, Navigation, and Control Conference and Exhibit, AIAA Paper 2005-6267},
year = {2005},
doi = {10.2514/6.2005-6267},
  address = {San Francisco, CA}
}

@book{Added_mass,
  author = {Newman, J. N.},
  title = {Marine Hydrodynamics},
  publisher = {MIT Press},
  address = {Cambridge, MA},
  year = {1977},
  doi = {10.7551/mitpress/4443.001.0001}
}

@techreport{Data_Correlation_for_Drag_Coefficient_for_Sphere,
  author = {Faith A. Morrison},
  title = {Data Correlation for Drag Coefficient for Sphere},
  institution = {Department of Chemical Engineering, Michigan Technological University},
  year = {2016},
  month = {November},
  address = {Houghton, MI}
}

@article{Atmosphere_Model_Ref1,
title = {Exploring the variability of the venusian thermosphere with the IPSL Venus GCM},
journal = {Icarus},
year = {2023},
doi = {10.1016/j.icarus.2022.115272},
author = {Antoine Martinez and Sébastien Lebonnois and Ehouarn Millour and Thomas Pierron and Enora Moisan and Gabriella Gilli and Franck Lefèvre},
  volume = {389},
  eid = {Paper 115272}
}

@article{Atmosphere_Model_Ref2,
title = {Wave analysis in the atmosphere of Venus below 100-km altitude, simulated by the LMD Venus GCM},
journal = {Icarus},
year = {2016},
doi = {10.1016/j.icarus.2016.06.004},
author = {Sébastien Lebonnois and Norihiko Sugimoto and Gabriella Gilli},
  volume = {278},
  pages = {38--51}
}

@article{Atmosphere_Model_Ref3,
author = {Lebonnois, Sébastien and Hourdin, Frédéric and Eymet, Vincent and Crespin, Audrey and Fournier, Richard and Forget, François},
title = {Superrotation of Venus' atmosphere analyzed with a full general circulation model},
journal = {Journal of Geophysical Research: Planets},
volume = {115},
number = {E6},
year = {2010},
doi = {10.1029/2009JE003458},
  eid = {Paper E06006}
}

@inproceedings{wind_model,
  author = {Bandinelli, Camilla and Capello, Elisa and Goel, Ashish and Rossi, Federico and Quadrelli, Marco Bruno},
  title = {Real time data-based wind model for a Venus Aerobot: development and testing},
  year = {2024},
  doi = {10.52202/078357-0100},
  booktitle = {IAF Space Exploration Symposium, 75th International Astronautical Congress (IAC 2024)},
  address = {Milan, Italy},
  pages = {902--910}
}

@article{Cable_Modeling,
author = {Williams, Paul},
title = {Cable Modeling Approximations for Rapid Simulation},
journal = {Journal of Guidance, Control, and Dynamics},
volume = {40},
number = {7},
pages = {1779-1788},
year = {2017},
doi = {10.2514/1.G002354}
}

@inproceedings{IIPW,
  author = {P. McGarey and B. Hockman and B. Sutin and J. Izraelevitz and Anthony Davis and J. Cutts and L. Dorsky and K. Baines},
  title = {A Tethered Towbody Payload for In and Sub-Cloud Sensing on Venus},
  booktitle = {18th International Planetary Probe Workshop (IPPW)},
  year = {2021}
}

@inproceedings{Quadrelli2024_IPPW,
  author    = {Quadrelli, M. and Dorsky, L. and Izraelevitz, J. and Goel, A. and Blomquist, R. and Marteau, E. and Cutts, J.},
  title     = {Modeling, Analysis, and Design of Dynamic Couplings in Planetary Tethered Aerobot Systems},
  booktitle = {IPPW},
  year      = {2024}
}

@book{Marine_vehicles,
  author = {M. S. Triantafyllou and F. S. Hover},
  title = {Maneuvering And Control Of Marine Vehicles},
  publisher = {Department of Ocean Engineering, Massachusetts Institute of Technology},
  address = {Cambridge, MA},
  year = {2003}
}

@incollection{PyChrono,
author="Tasora, Alessandro
and Serban, Radu
and Mazhar, Hammad
and Pazouki, Arman
and Melanz, Daniel
and Fleischmann, Jonathan
and Taylor, Michael
and Sugiyama, Hiroyuki
and Negrut, Dan",
editor="Kozubek, Tom{\'a}{\v{s}}
and Blaheta, Radim
and {\v{S}}{\'i}stek, Jakub
and Rozlo{\v{z}}n{\'i}k, Miroslav
and {\v{C}}erm{\'a}k, Martin",
title="Chrono: An Open Source Multi-physics Dynamics Engine",
booktitle="High Performance Computing in Science and Engineering",
year="2016",
publisher="Springer International Publishing",
address="Cham",
pages="19--49",
doi = "10.1007/978-3-319-40361-8_2"
}

@inproceedings{SpaRT_publication,
author = {Virgili-Llop, Josep and Drew, II, Jerry V. and Romano, Marcello},
booktitle = {6th International Conference on Astrodynamics Tools and Techniques (ICATT)},
year = {2016},
month = {03},
pages = {},
title = {Spacecraft Robotics Toolkit: an Open-Source Simulator for Spacecraft Robotic Arm Dynamic Modeling And Control},
  url = {https://github.com/NPS-SRL/SPART},
  address = {Darmstadt, Germany}
}

@article{SlidesRef5,
author = {Saha, Subir},
year = {1997},
month = {05},
pages = {301--304},
title = {A decomposition of the manipulator inertia matrix},
volume = {13},
number = {2},
journal = {IEEE Transactions on Robotics and Automation},
doi = {10.1109/70.563652}
}

@article{SlidesRef6,
    author = {Saha, S. K.},
    title = {Dynamics of Serial Multibody Systems Using the Decoupled Natural Orthogonal Complement Matrices},
    journal = {Journal of Applied Mechanics},
    volume = {66},
    number = {4},
    pages = {986-996},
    year = {1999},
    month = {12},
    issn = {0021-8936},
    doi = {10.1115/1.2791809}
}

@article{Stratosail,
title = {A method for balloon trajectory control},
journal = {Advances in Space Research},
volume = {30},
number = {5},
pages = {1227-1232},
year = {2002},
issn = {0273-1177},
doi = {10.1016/S0273-1177(02)00526-4},
author = {K.M. Aaron and M.K. Heun and K.T. Nock},
}

@article{Sail_Dynamics,
title = {Modelling and performance analysis of a tether and sail-based trajectory control system for extra-terrestrial scientific balloon missions},
journal = {Acta Astronautica},
volume = {160},
pages = {527-537},
year = {2019},
issn = {0094-5765},
doi = {10.1016/j.actaastro.2018.12.030},
author = {Christopher D. Yoder and Thomas R. Gemmer and Andre P. Mazzoleni}
}

@article{Drone_Dynamics1,
author = {Colton, Mark and Sun, Liang and Carlson, Daniel and Beard, Randal W.},
year = {2011},
month = {01},
pages = {78-107},
title = {Multi-vehicle dynamics and control for aerial recovery of micro air vehicles},
volume = {9},
number = {1/2},
journal = {International Journal of Vehicle Autonomous Systems},
doi = {10.1504/IJVAS.2011.038181}
}

@inproceedings{Drone_Dynamics2,
author = {Nichols, Joseph and Sun, Liang},
year = {2012},
month = {10},
pages = {},
title = {Autonomous Aerial Rendezvous of Small Unmanned Aircraft Systems using A Towed Cable System},
booktitle = {43rd Annual International Symposium of the Society of Flight Test Engineers},
  address = {Fort Walton Beach, FL}
}

@book{Drone_Dynamics3,
author={Beard, Randal W. and McLain, Timothy W.},
  title={Small Unmanned Aircraft: Theory and Practice},
  publisher = {Princeton University Press},
  year={2012},
  doi = {10.1515/9781400840601},
  address = {Princeton, NJ}
}

@article{phosphineOriginal,
  author = {Greaves, J. S. and Richards, A. M. S. and Bains, W. and Rimmer, P. B. and Sagawa, H. and Clements, D. L. and Seager, S. and Petkowski, J. J. and Sousa-Silva, C. and Ranjan, S. and Drabek-Maunder, E. and Fraser, H. J. and Cartwright, A. and Mueller-Wodarg, I. and Zhan, Z. and Friberg, P. and Coulson, I. and Lee, E'lisa and Hoge, J.},
  title = {Phosphine gas in the cloud decks of Venus},
  journal = {Nature Astronomy}, volume = {5}, pages = {655--664}, year = {2021},
  doi = {10.1038/s41550-020-1174-4},
  number = {7}
}

@article{villanueva2021,
  author = {Villanueva, G. L. and Cordiner, M. and Irwin, P. G. J. and de Pater, I. and Butler, B. and Gurwell, M. and Milam, S. N. and Nixon, C. A. and Luszcz-Cook, S. H. and Wilson, C. F. and Kofman, V. and Liuzzi, G. and Faggi, S. and Fauchez, T. J. and Lippi, M. and Cosentino, R. and Thelen, A. E. and Moullet, A. and Hartogh, P. and Molter, E. M. and Charnley, S. and Arney, G. N. and Mandell, A. M. and Biver, N. and Vandaele, A. C. and de Kleer, K. R. and Kopparapu, R.},
  title = {No evidence of phosphine in the atmosphere of Venus from independent analyses},
  journal = {Nature Astronomy}, volume = {5}, pages = {631--635}, year = {2021},
  doi = {10.1038/s41550-021-01422-z},
  number = {7}
}

@article{snellen2021,
  author = {Snellen, I. A. G. and Guzman-Ramirez, L. and Hogerheijde, M. R. and Hygate, A. P. S. and van der Tak, F. F. S.},
  title = {Re-analysis of the 267 GHz ALMA observations of Venus: No statistically significant detection of phosphine},
  journal = {Astronomy \& Astrophysics}, volume = {644}, pages = {L2}, year = {2020},
  doi = {10.1051/0004-6361/202039717}}

@article{denoc_evolution,
author = {Saha, Subir and Shah, S. and Nandihal, Paramanand},
year = {2013},
title = {Evolution of the DeNOC-based dynamic modelling for multibody systems},
journal = {Mechanical Sciences},
doi = {10.5194/ms-4-1-2013},
  volume = {4},
  number = {1},
  pages = {1--20}
}

@article{sutherland,
author = {William Sutherland},
title = {The viscosity of gases and molecular force},
journal = {The London, Edinburgh, and Dublin Philosophical Magazine and Journal of Science},
year = {1893},
doi = {10.1080/14786449308620508},
  volume = {36},
  number = {223},
  pages = {507--531}
}

@article{Morrish1996,
  author  = {Morrish, L. and Cartmell, M. P. and Taylor, A. J.},
  title   = {Cable stretch asymmetries in multi-cable spreader suspension systems undergoing combined translations and rotations},
  journal = {Proceedings of the Institution of Mechanical Engineers, Part C: Journal of Mechanical Engineering Science},
  year    = {1996},
  volume  = {210},
  number  = {3},
  pages   = {225--237},
  doi     = {10.1243/PIME_PROC_1996_210_192_02}
}

@inproceedings{VISTA2023,
  author    = {Izenberg, Noam R. and Scott, Valerie and Fultz, Brent},
  title     = {{VISTA}: {Venus} in Situ Transfer and Analysis Mission Concept},
  booktitle = {2023 IEEE Aerospace Conference},
  year      = {2023},
  doi       = {10.1109/AERO55745.2023.10115688},
  address = {Big Sky, MT},
  pages = {1--17}
}

@inproceedings{Izraelevitz_IPPW_2025,
  author = {J. Izraelevitz and others},
  title = {Third Generation Prototype and Relevant Environmental Testing of a Venus Variable-Altitude Aerobot},
  booktitle = {IPPW},
  year = {2025},
  institution = {NASA's Jet Propulsion Laboratory, California Institute of Technology}
}

\end{document}